\RequirePackage{fix-cm}
\documentclass[preprint,10pt]{elsarticle}              

\usepackage{amssymb}
\usepackage{amsmath}

\usepackage{amsfonts}
\usepackage{amsthm}
\usepackage{bm}

\usepackage{subcaption}
\usepackage[table]{xcolor}
\usepackage{booktabs}
\usepackage{multirow}
\usepackage{array}

\usepackage{textcomp}
\usepackage[hyphens]{url}
\usepackage[hidelinks]{hyperref}

\usepackage{orcidlink}
\usepackage{algorithmic}

\newcommand{\fig}[1]{Fig.~\ref{#1}}
\newcommand{\tab}[1]{Table~\ref{#1}}

\journal{Acta Astronautica}  
\begin{document}
\begin{frontmatter}

\title{NMPC-Based Hybrid Offline--Online Trajectory Control \\for Final Approach to Spinning Space Debris}

\author[aff1]{Kenta Iizuka\orcidlink{0009-0009-7254-3024}}
\author[aff2]{Kentaro Uno\orcidlink{0000-0002-2647-2124}\corref{cor1}}
\author[aff3]{Keisuke Takehana\orcidlink{0009-0009-2397-4047}}
\author[aff2]{Kazuya Yoshida\orcidlink{0000-0003-3889-5877}}
\author[aff3,aff1,aff4]{Toshinori Kuwahara\orcidlink{0000-0003-3629-5173}\corref{cor1}}

\cortext[cor1]{%
Corresponding authors: Kentaro Uno and Toshinori Kuwahara.
6-6-11 Aoba, Aramaki, Aoba-ku, Sendai 980-8579, Japan.
E-mail addresses: \mbox{unoken@tohoku.ac.jp} (K. Uno),
\mbox{toshinori.kuwahara.b3@tohoku.ac.jp} (T. Kuwahara).
}

\affiliation[aff1]{
    organization={Department of Aerospace Engineering,
    Graduate School of Engineering, Tohoku University},
    city={Sendai},
    postcode={980-8579},
    country={Japan}
}
\affiliation[aff2]{
    organization={New Industry Creation Hatchery Center (NICHe),
    Tohoku University},
    city={Sendai},
    postcode={980-8579},
    country={Japan}
}
\affiliation[aff3]{
    organization={Research Center for Green X-Tech,
    Green Goals Initiative, Tohoku University},
    city={Sendai},
    postcode={980-8579},
    country={Japan}
}
\affiliation[aff4]{
    organization={Research Center for Space Cross-Tech,
    Green Goals Initiative, Tohoku University},
    city={Sendai},
    postcode={980-8579},
    country={Japan}
}

\begin{abstract}
Autonomous final approach to spinning non-cooperative targets requires handling target-motion uncertainty, safety-critical proximity constraints, and trajectory correction based on online-updated target-motion predictions.
This paper presents a hybrid offline--online trajectory control framework with autonomous candidate-trajectory switching for the final approach to spinning space debris.
A pre-optimized offline trajectory is used as the nominal reference to preserve the globally planned approach behavior, while online nonlinear model predictive control (NMPC) generates corrective candidate trajectories from updated target-state predictions while approaching.
Rather than replacing the reference trajectory at every replanning step, the proposed method switches to an online-optimized trajectory only when necessary, specifically when the current trajectory exhibits degraded reachability or significant collision risk, and when the newly replanned trajectory is expected to improve terminal performance.
The NMPC problem incorporates a six-state planar rigid-body model, rotating geometry-dependent keep-out-zone constraints, and target-synchronized docking-port objectives.
The proposed method is implemented in dynamic simulations, and the results demonstrate terminal docking-port accuracy and docking-face alignment under target-motion uncertainty, avoiding the collision observed in offline-only guidance.
\end{abstract}



\begin{keyword}
Autonomous rendezvous
\sep Hybrid trajectory control
\sep Nonlinear model predictive control (NMPC)
\sep Orbital robotics
\sep Proximity operations
\sep Spinning target
\end{keyword}

\end{frontmatter}


\section{INTRODUCTION}
\label{sec:introduction}
The significant increase in space debris---defunct satellites and spent rocket upper stages in Earth orbit---has become a critical concern in recent years. These objects travel at velocities of several kilometers per second in an uncontrolled manner, leading to a significant risk of collisions with operational spacecraft as well as other debris. The continued accumulation of such debris may ultimately trigger a crucial cascade of collision events, known as the {\it Kessler syndrome}~\cite{kessler1978collision}.
Against this background, Active Debris Removal (ADR), a key component of On-Orbit Servicing (OOS), has emerged as an important research area, with extensive efforts in research and development being actively pursued worldwide. Commercial entities (e.g., Astroscale in Japan, ClearSpace in Switzerland, and OrbitGuardians in the U.S.) have begun to demonstrate and deploy ADR technologies in orbit, highlighting the growing momentum toward practical implementation.

\begin{figure}[t!]
    \centering
    \includegraphics[width=0.8\linewidth]{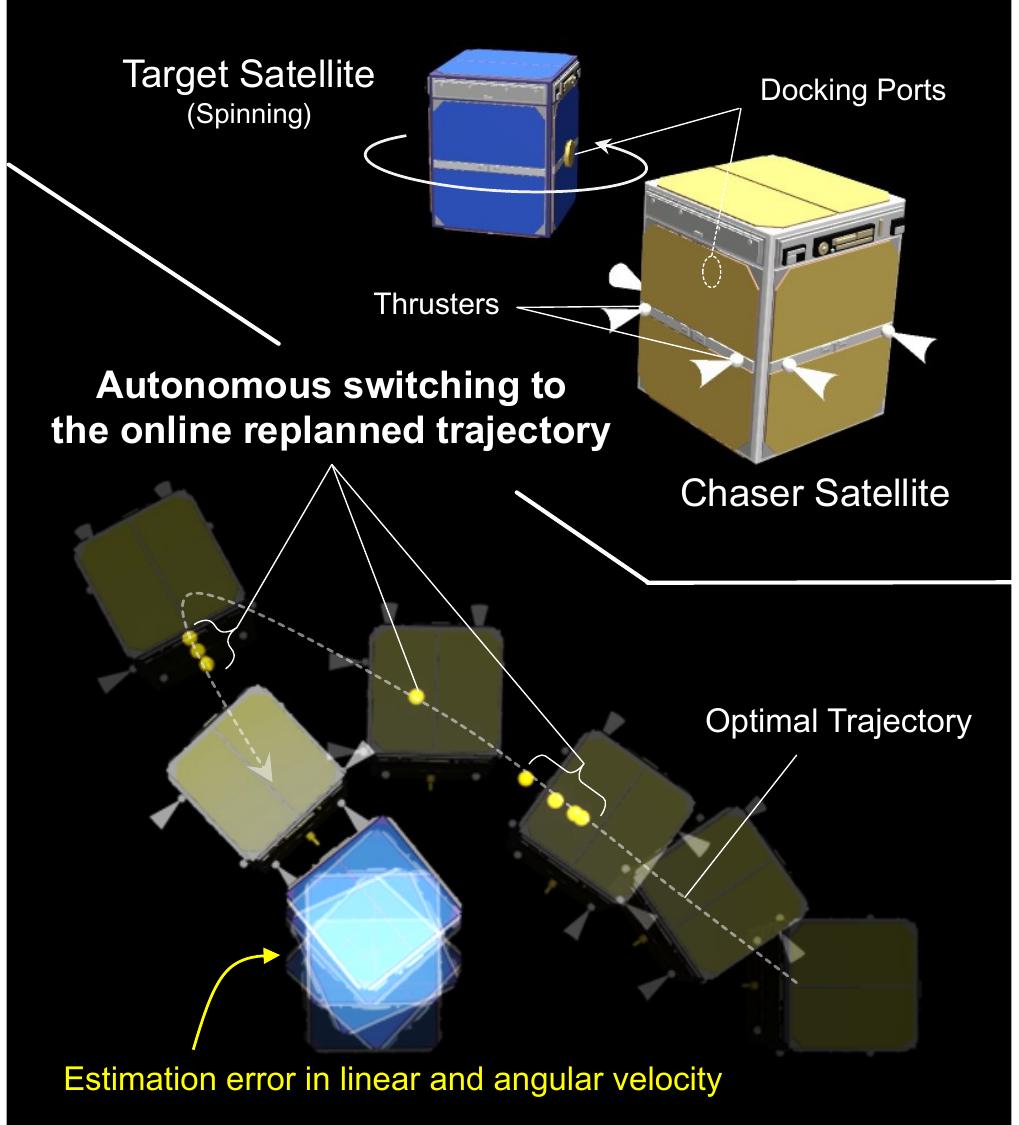}
    \caption{Overview of the proposed method for the final approach to a spinning target. Even when translational and angular velocity errors exist in the pre-estimated motion of the target, online replanning of the approach trajectory enables accurate terminal approach while maintaining alignment between the chaser docking-interface normal and the target docking-port normal.}
    \label{fig1}
\end{figure}

Among various ADR approaches~\cite{ledkov2022review,shan2016,wormnes2013,ishige2004}, contact-based capture using robotic manipulators has been considered as a promising solution due to its capability for precise grasping and advanced post-capture attitude control.
Furthermore, manipulator-based capture techniques are highly relevant to advanced OOS missions, such as satellite servicing, repair, and refueling, highlighting their versatility and scalability.
Incorporating such a robotic-arm capturing mission, a robotic space debris removal operation can be divided into the following phases, along with representative prior work for each stage:
\begin{enumerate}
    \item Ground-based observation and characterization of the target debris~\cite{mehrholz2002detecting,muntoni2021crowded}
    \item Orbital tracking and far-range rendezvous by the chaser spacecraft~\cite{luo2014survey,woffinden2009optimal,okasha2011relative,petit2011vision,gurfil2025unified}
    \item Close-range in-situ observation for precise estimation of the target motion~\cite{jasiobedski2001pose,hirano2018deep,uno2024structure,price2023render,takahashi2025two,sajjad2025tiny,furuta2025online}
    \item Final approach (i.e., close-range rendezvous), including relative motion synchronization~\cite{wang2023trajectory,ohya2025approach,chen2022ground,boyarko2011_optimal_rendezvous,ventura2017_fast_guidance,iizuka2025optimal,park2017_nmpc_rotating_target,li2017_mpc_tumbling_target,dong2020_tube_robust_mpc,albee2021_robust_pipeline} 
    \item Physical capture, post-capture motion stabilization, and berthing~\cite{yoshida2002ets,uyama2012impedance,nagaoka2018repeated,matsushita2020experimental,dongming2020impedance,uchida2024space}
\end{enumerate}
Among these phases, the final approach is particularly challenging for a spinning object, referred to as the {\it target}, as precise pose alignment for docking must be achieved while simultaneously avoiding unintended collisions during close-range operations. The servicing spacecraft, referred to as the {\it chaser}, must therefore approach the target in a collision-free manner, making the generation of a feasible and safe proximity trajectory a central challenge in such missions (see \fig{fig1}).
In general, this final-approach phase may include a preceding three-dimensional maneuver to acquire an appropriate approach geometry before the terminal capture-oriented maneuver begins.
The present study focuses specifically on the subsequent terminal segment, in which the chaser has already reached the vicinity of the prescribed approach geometry and must generate and track a safe trajectory while remaining synchronized with the spinning target.
Accordingly, the complete three-dimensional approach-geometry acquisition problem is outside the scope of the present study.

\subsection{Related Works}
Safety constraints are fundamental requirements in rendezvous and proximity operations (RPO), and they become particularly critical in the final approach phase, where the chaser must approach the target closely while avoiding unintended collisions.
A well-established safety concept in rendezvous and proximity operations is the {\it keep-out sphere (KOS)}, which defines a restricted spherical region around the target spacecraft.
Murakami~{\it et al.} described a practical rendezvous scenario based on the approach ellipsoid and KOS, in which the KOS is employed as a target-centered safety region for conventional rendezvous operations~\cite{murakami2015_practical_rendezvous}.
Such simple circular or spherical keep-out regions are intuitive and operationally interpretable.

However, in docking and capture-oriented final approach missions, the chaser must not only avoid unsafe regions but also approach the target from an admissible direction.
To address this requirement, safety regions have been combined with approach-direction constraints such as docking corridors.
Zappulla~{\it et al.} proposed a real-time autonomous proximity maneuvering and docking method based on an adaptive artificial potential field approach, where the approach motion is guided while considering a {\it keep-out zone} (KOZ), which represents a two-dimensional counterpart of KOS, as well as a docking corridor around the target~\cite{zappulla2019}.
Such corridor-based formulations are more suitable for docking than a simple KOS because they can restrict the final approach direction while maintaining collision avoidance.
Nevertheless, these safety constraints are often represented by conservative geometric regions such as circles, spheres, cones, or prescribed corridors.
Although such formulations are effective for avoiding collision, they can excessively restrict feasible approach paths in extreme close-range operations, particularly when the chaser must approach a tumbling target closely enough for robotic manipulation.

Several path-planning methods have been investigated to generate collision-free proximity trajectories under such safety constraints.
Artificial-potential-field-based approaches are attractive because of their computational simplicity and real-time applicability.
In these methods, repulsive fields are assigned to unsafe regions, whereas attractive fields are assigned to the desired docking or capture location.
Extensions such as the improved disturbed fluid method (IDFM) have also been studied to generate smooth paths around complex-shaped spacecraft~\cite{wang2023trajectory}.
Ohya~{\it et al.} investigated approach guidance and control for a tumbling non-cooperative target using an adaptive artificial potential field method~\cite{ohya2025approach}.
Chen~{\it et al.} demonstrated a ground experiment of safe proximity control for a complex-shaped spacecraft, where a chaser approached a narrow region around a slowly rotating target in a two-dimensional experimental setup~\cite{chen2022ground}.
These studies provide useful insights into real-time path planning and experimental validation around complex-shaped targets.
However, potential-field-based methods do not directly optimize mission-level performance indices such as energy consumption, actuator usage, terminal accuracy, or dynamic feasibility.
Therefore, they are not always suitable when the generated trajectory must be both collision-free and executable under spacecraft input constraints.

Optimization-based trajectory planning has been widely studied to explicitly consider system dynamics, actuator constraints, terminal requirements, and collision-avoidance constraints.
Boyarko~{\it et al.} formulated optimal rendezvous trajectories between a controlled spacecraft and a tumbling object while considering the relative motion between the chaser and the rotating target~\cite{boyarko2011_optimal_rendezvous}.
Ventura~{\it et al.} proposed a fast and near-optimal guidance method for docking to an uncontrolled spacecraft, aiming to generate computationally efficient docking trajectories toward a tumbling target~\cite{ventura2017_fast_guidance}.
As another example of optimization-based close-proximity trajectory generation, Iizuka~{\it et al.} proposed an offline optimal control method for proximity operations toward a spinning non-cooperative target under idealized conditions~\cite{iizuka2025optimal}.
The method generated collision-free and capture-feasible approach trajectories by accounting for the predicted target motion and state-dependent safety constraints around the target.
The resulting trajectories were also shown to be reproducible with high accuracy under on/off thruster actuation, suggesting the practical compatibility of optimization-based trajectory generation with realistic spacecraft actuation systems.

Although optimization-based methods can explicitly shape the trajectory while satisfying safety and terminal requirements, many of them rely on predicted target motion and nominal system models.
Therefore, when observation noise, model uncertainty, or external disturbances are present, directly tracking a precomputed trajectory may degrade terminal accuracy and may compromise safety or capture success.
This limitation motivates the use of online feedback optimization and replanning.

Nonlinear model predictive control (NMPC) has also been studied as an online optimization approach for autonomous rendezvous and docking with rotating or tumbling targets.
Park~{\it et al.} investigated NMPC for spacecraft rendezvous and docking with a rotating target~\cite{park2017_nmpc_rotating_target}.
Li~{\it et al.} proposed an MPC method for autonomous rendezvous and docking with a tumbling target~\cite{li2017_mpc_tumbling_target}.
Dong~{\it et al.} developed a tube-based robust output-feedback MPC framework to address measurement errors, dynamic uncertainties, and control deviations during autonomous rendezvous and docking with a tumbling target~\cite{dong2020_tube_robust_mpc}.
Albee~{\it et al.} proposed a robust observation, planning, and control pipeline for autonomous rendezvous with tumbling targets by integrating target-state estimation, motion planning, uncertainty characterization, and robust tube MPC~\cite{albee2021_robust_pipeline}.
These studies demonstrate the effectiveness of online optimization and robust control for proximity operations while accounting for coupled translational and rotational motion and various sources of uncertainty.
In contrast, the present study focuses on the integration and autonomous management of an offline-optimized nominal trajectory and online NMPC-generated candidate trajectories under close-proximity safety constraints. 
The proposed framework continuously retains an active reference trajectory while online replanning generates candidate trajectories, and a dedicated switching logic determines whether a candidate should replace the active reference.

However, applying online optimization throughout the entire close-proximity maneuver is not always efficient.
In the final approach to a spinning target, the onboard optimizer must repeatedly solve a nonlinear constrained problem that includes computationally complex dynamics, input limits, terminal docking requirements, and safety constraints that vary with the target motion.
This computational load becomes more severe when the feasible region is restricted by close-range safety constraints.
Periodic replanning based on updated state information can improve the reference trajectory when the predicted target motion or chaser state changes. 
However, a newly generated feasible trajectory does not necessarily provide a meaningful improvement over the currently active reference. 
Therefore, unconditionally replacing the active reference at every replanning instant may introduce frequent changes in the commanded path and actuation even when the expected performance improvement is marginal.
On the other hand, an offline-generated nominal trajectory can remain sufficiently valid under nominal conditions and can provide a globally planned reference that reflects the desired approach behavior.

These observations indicate that offline trajectory optimization and online NMPC should be treated as complementary rather than mutually exclusive approaches.
Offline optimization can provide a nominal reference trajectory that is globally planned and practically executable, whereas online NMPC can compensate for deviations caused by uncertainty when necessary.


\subsection{Contribution}
Motivated by the aforementioned research requirement, this paper proposes a novel hybrid proximity guidance framework that integrates an offline-generated reference trajectory with online nonlinear model predictive control (NMPC) for the final approach to a spinning non-cooperative target.

In the proposed framework, the servicer normally tracks the offline reference trajectory and switches to an NMPC-based replanned trajectory only when 
trajectory deviations caused by disturbances or target-motion prediction errors become significant. 
To manage this transition, an autonomous switching algorithm is further developed to determine whether and when the chaser spacecraft should adopt a newly replanned trajectory. 
This architecture aims to improve robustness against uncertainty while limiting unnecessary online trajectory replacement.

The proposed method is applied to the proximity guidance problem for a spinning non-cooperative target under geometry-dependent KOZ constraints. Numerical simulations demonstrate that the proposed approach achieves safe and accurate close-proximity guidance while maintaining robustness against uncertainty.

The contributions of this paper are summarized as follows:
\begin{itemize}
    \item A geometry-dependent KOZ formulation is introduced for extreme close-range terminal approach as a state-dependent geometric constraint that varies according to the relative position and attitude between the chaser and the spinning target.
    \item An integrated offline–online guidance architecture is proposed, where a high-quality offline optimal trajectory is used as the nominal reference and online NMPC-generated candidates are adopted only when necessary, thereby supporting online implementation while enabling adaptive correction against uncertainty.
    \item An autonomous switching algorithm for managing the transition from offline trajectory tracking to online replanning is proposed, and its effectiveness is demonstrated through dynamic simulations with prediction errors.
\end{itemize}

\section{PROBLEM FORMULATION}
\label{sec:problem formulation}
This study focuses on the final approach phase of an on-orbit servicing mission in which a servicing spacecraft approaches a spinning debris object or a non-cooperative satellite.
The objective of this study is to guide the servicing spacecraft, namely, the {\it chaser}, to a relative position and attitude from which safe and feasible capture can be initiated.
This study considers the terminal segment of the final approach in an on-orbit servicing mission toward a spinning non-cooperative target. 
The preceding three-dimensional maneuver required to acquire the prescribed approach geometry associated with the target spin axis is assumed to have been completed before the maneuver considered here. 
Before initiating this terminal segment, the relative state of the chaser and the rotational state of the target are assumed to have been estimated through the preceding rendezvous and observation phases.
These latest on-orbit estimates are used to define the initial condition and generate the nominal reference trajectory for the terminal approach.
The objective is to guide the chaser from this established approach condition to a relative position and attitude from which safe and feasible capture can be initiated while accounting for target-motion uncertainty and close-proximity collision-avoidance constraints.

\subsection{Reference Frames and Rotation Convention}
\label{subsec:reference_frames}
The terminal-approach problem is formulated in a local inertial frame
$\mathcal{F}_{I}=\{O_I,x_I,y_I\}$, whose axes are treated as nonrotating over the short-duration maneuver considered in this study.
The chaser and target body-fixed frames are denoted by
$\mathcal{F}_{C}=\{O_C,x_C,y_C\}$ and
$\mathcal{F}_{T}=\{O_T,x_T,y_T\}$, respectively, with their origins located at the corresponding centers of mass.
Unless otherwise specified, position and velocity vectors are expressed in the local inertial frame $\mathcal{F}_{I}$.

The attitude angles $\theta$ and $\theta_t$ are defined as the counterclockwise orientations of the chaser and target body-fixed $x$-axes, respectively, measured from the inertial $x_I$-axis.
For a generic body-fixed frame $\mathcal{F}_{B}$, the coordinate transformation from body-fixed vector components to local-inertial vector components is defined as
\begin{equation}
{}^{I}\bm{R}_{B}(\theta)
=
\begin{bmatrix}
\cos\theta & -\sin\theta \\
\sin\theta & \cos\theta
\end{bmatrix}.
\label{eq:rotation_matrix}
\end{equation}
Although this matrix has the same numerical form as a two-dimensional active rotation matrix, it is used here as a passive coordinate transformation between vector representations in the body-fixed and local inertial frames.
Thus, a vector represented in the body-fixed frame as ${}^{B}\bm{q}$ is expressed in the local inertial frame as
\begin{equation}
{}^{I}\bm{q}
=
{}^{I}\bm{R}_{B}(\theta)\,{}^{B}\bm{q}.
\end{equation}
The inverse transformation is given by
\begin{equation}
{}^{B}\bm{R}_{I}(\theta)
=
{}^{I}\bm{R}_{B}^{\top}(\theta).
\end{equation}

An LVLH or other orbiting frame is commonly used when orbital relative dynamics are explicitly considered.
The present study, however, focuses on the short-duration terminal close-proximity segment rather than on orbital relative motion itself.
Accordingly, orbital-frame rotation and the associated orbital relative-dynamics effects are neglected, and the local frame is treated as inertial during the considered maneuver.

\subsection{Planar Dynamics in Orbit}
\label{subsec:mission_and_dynamics}
This study considers the final approach to a large spinning space debris object, such as a spent rocket body or a defunct spacecraft, as a representative scenario for contact-based active debris removal.
Large and massive objects are important ADR targets because their removal can effectively contribute to long-term debris-environment remediation, and rocket bodies and spacecraft constitute the dominant mass population in LEO~\cite{liou2011adr}.
Previous spinning-motion assessment studies have investigated the spin-axis orientation and spin-rate evolution of debris objects, including rocket bodies, and have discussed ``flat-spin'' transition behavior in the attitude evolution of such objects~\cite{esa2022_tumbling_motion_assessment}.

Motivated by these observations, this paper focuses on a representative case in which the target locally exhibits dominant single-axis spinning motion.
For the terminal approach segment defined above, the guidance problem is formulated on the plane perpendicular to the target spin axis.
This planar formulation represents the translational and rotational motion relevant to the terminal maneuver within the prescribed approach geometry.
Within this plane, both the chaser and the target are modeled as planar rigid bodies.
The chaser has two translational degrees of freedom and one rotational degree of freedom.
The chaser state $\bm{x}$ and control input $\bm{u}$ are defined as
\begin{equation}
\bm{x} =
\begin{bmatrix}
x & y & \theta & v_x & v_y & \omega
\end{bmatrix}^{\top},
\quad
\bm{u} =
\begin{bmatrix}
F_x & F_y & \tau
\end{bmatrix}^{\top},
\label{eq:state_input}
\end{equation}
where $(x,y)$ and $\theta$ denote the position and attitude of the chaser in the local inertial frame, $(v_x,v_y)$ and $\omega$ are the corresponding translational and angular velocities, and $(F_x,F_y,\tau)$ are the control forces and torque.

The chaser dynamics are given by
\begin{equation}
\dot{\bm{x}} = f(\bm{x},\bm{u})
=
\begin{bmatrix}
v_x &
v_y &
\omega &
F_x/m &
F_y/m &
\tau/I
\end{bmatrix}^{\top},
\label{eq:chaser_dynamics}
\end{equation}
where $m$ is the chaser mass and $I$ is the moment of inertia about its center of mass.
It is important to note that, although continuous-valued forces and torque are used in the trajectory optimization, the actual propulsion system is realized by discrete on/off thrusters, as described in Section~\ref{subsec:onoff_thruster}.

\subsection{Target Motion and Capture-Feasible Terminal Configuration}
\label{subsec:target motion}
The nominal target motion is described by the center-of-mass position $\bm{p}_t(t)$ and attitude angle $\theta_t(t)$, where
\begin{equation}
\bm{p}_t(t)=
\begin{bmatrix}
x_t(t)\\
y_t(t)
\end{bmatrix}.
\label{eq:target_position}
\end{equation}

Let $\bm{v}_t^{\mathrm{nom}}=[v_{x,t}^{\mathrm{nom}},\,v_{y,t}^{\mathrm{nom}}]^\top$ and $\omega_t^{\mathrm{nom}}$ denote the nominal translational and angular velocities of the target, respectively.
The nominal target motion is then given by
\begin{equation}
\bm{p}_t(t)
=
\bm{p}_{t,0}
+
\bm{v}_t^{\mathrm{nom}}t,
\label{eq:target_translation}
\end{equation}
\begin{equation}
\theta_t(t)
=
\theta_{t,0}
+
\omega_t^{\mathrm{nom}}t.
\label{eq:target_rotation}
\end{equation}

The planner predicts the future pose of the target based on this nominal motion model for reference trajectory generation.
In the robustness evaluation, deviations from this nominal prediction are represented by deterministic and stochastic perturbations applied to the actual target motion, including translational-velocity bias, angular-rate variation, and random-walk components.
These perturbations represent target-motion uncertainty and are distinct from independent navigation or state-estimation errors.
Independent sensor measurement and navigation-estimation uncertainties are not modeled separately in the present simulations.

Let the desired docking or capture point on the target surface be defined in the target body-fixed frame as ${}^{T}\bm{p}_{\mathrm{dock}}$.
The corresponding goal position expressed in the local inertial frame is given by
\begin{equation}
{}^{I}\bm{p}_{\mathrm{goal}}(t)
=
{}^{I}\bm{p}_t(t)
+
{}^{I}\bm{R}_{T}(\theta_t(t))
{}^{T}\bm{p}_{\mathrm{dock}},
\label{eq:goal_position_general}
\end{equation}
where ${}^{I}\bm{R}_{T}$ denotes the target-body-to-inertial coordinate transformation defined in Section~\ref{subsec:reference_frames}.

The terminal attitude objective is defined such that the docking interface of the chaser is aligned with the corresponding interface of the target, with the two interfaces facing each other at the terminal configuration.
Accordingly, the desired terminal attitude $\theta_{\mathrm{goal}}(t)$ is determined from the target attitude so that the chaser is aligned with the normal direction of the docking face during the final approach.

Based on these definitions, the terminal condition is specified as a target-synchronized relative configuration in which the chaser reaches the desired position and attitude with sufficient accuracy while satisfying the safety constraints.
Therefore, the problem addressed in this paper is not a simple neighborhood-reaching problem, but a proximity guidance problem toward a capture-feasible terminal configuration that requires both relative-position convergence and relative-attitude alignment.

\section{METHOD}
\label{sec:method}
\begin{figure}[t]
    \centering
    \includegraphics[width=1.0\linewidth]{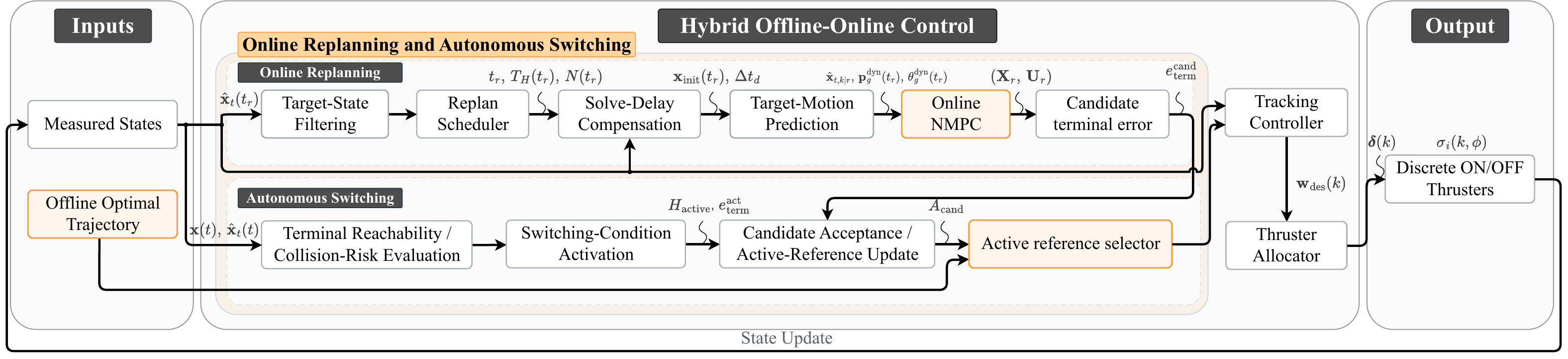}
    \caption{
    Detailed procedure for online replanning and autonomous trajectory switching in the proposed hybrid guidance framework. Online NMPC generates candidate trajectories using target-state predictions, and each candidate is evaluated in terms of terminal reachability, predicted safety risk, and expected terminal-performance improvement. The active reference is replaced only when the switching criteria are satisfied.
    }
    \label{fig:proposed_method_diagram}
\end{figure}
This section presents the proposed hybrid offline--online guidance framework for the final approach to a spinning non-cooperative target.
The framework consists of four main components: offline reference trajectory generation, online replanning and candidate trajectory generation, autonomous switching and active-reference update, and on/off thruster-based trajectory execution.
Figure~\ref{fig:proposed_method_diagram} illustrates the detailed procedure for online replanning and autonomous trajectory switching, including the input and output relationships among the principal processing blocks.

The offline trajectory serves as the nominal reference, while online replanning generates updated candidate trajectories using the latest target-state prediction.
The autonomous switching logic determines whether a candidate should replace the currently active reference, and the selected reference is subsequently executed through the on/off thruster-based tracking system.
The detailed formulation of each component is presented in the following subsections.

\subsection{Offline Reference Trajectory Generation}
\label{subsec:offline_reference_generation}
The first component of the proposed framework is the generation of a nominal reference trajectory by offline optimization.
The offline reference trajectory is generated once before the terminal-approach maneuver using the latest on-orbit estimates of the chaser state and target rotational motion.
Here, offline denotes that the optimization is performed outside the real-time NMPC replanning loop; it does not imply that the trajectory is computed before launch or without on-orbit state information.
The trajectory is generated using the nominal target motion and planar chaser dynamics defined in Section~\ref{sec:problem formulation}.
The offline optimization method is based on the trajectory generation framework developed in~\cite{iizuka2025optimal}.
The resulting trajectory serves as the initial active reference when the terminal approach begins.

\paragraph{Geometry-dependent KOZ constraint}
For close-proximity approach to a spinning non-cooperative target, the collision-avoidance region around the target must be designed so that safety is maintained while access to the terminal approach direction remains possible.
A uniformly circular exclusion region is overly conservative for the final approach phase because it may block the desired capture corridor~\cite{zappulla2019}.
Corridor-based KOZ formulations can mitigate this conservatism by allowing the chaser to approach the target from a prescribed direction.
However, when the chaser and target are modeled as finite-size rigid bodies, collision risk depends not only on the chaser's center-of-mass position but also on the relative attitude and geometry between the two bodies.
Therefore, a position-only KOZ or a fixed docking corridor is insufficient for representing the admissible region during extreme close-range approach to a spinning target.

To address this issue, this study introduces {\it a geometry-dependent KOZ}, which is formulated as a state-dependent geometric constraint that changes according to the relative position and attitude between the chaser and the target.
This formulation allows the terminal approach corridor to be opened only when the chaser is sufficiently close to the target and properly aligned with the docking face, while maintaining conservative collision avoidance during the general approach phase.
In this study, two KOZ modes are considered: \textit{Conservative Mode} and \textit{Terminal-Access Mode}.

In \textit{Conservative Mode}, the chaser is not yet sufficiently close to the target or is not properly aligned with the docking face.
In this mode, a circular exclusion region of radius $r_{\mathrm{safe}}$ is imposed around the target center of mass to ensure basic collision avoidance.
In addition, two frontal half-elliptical KOZ regions are introduced to prevent inappropriate frontal intrusion during the general approach phase.
The frontal KOZ is modeled as half-ellipses with major axis $r_{\mathrm{safe}}$ and minor axis $r_{\mathrm{safe}}/2$.

In \textit{Terminal-Access Mode}, the chaser is sufficiently close to the target and properly aligned with the docking face.
In this mode, the circular exclusion region is relaxed on the docking-face side, while the frontal elliptical KOZ remains enforced to avoid structural interference.
This enables access to the terminal approach corridor while avoiding dangerous contact modes such as corner-to-corner collision.

The basic safety distance $r_{\mathrm{safe}}$ is defined based on the worst-case contact condition between the planar square-base models of the chaser and the target:
\begin{equation}
r_{\mathrm{safe}}
=
\frac{\sqrt{2}}{2}l_s
+
\frac{\sqrt{2}}{2}l_t
+
l_{\mathrm{margin}},
\label{eq:safety_distance}
\end{equation}
where $l_s$ and $l_t$ denote the side lengths of the square-base chaser and target, respectively, and $l_{\mathrm{margin}}$ is a safety margin.
In this study, $l_{\mathrm{margin}}$ is set to $10\%$ of $l_s$.
This distance corresponds to the worst-case corner-to-corner separation with an additional safety margin.

The KOZ mode switches from \textit{Conservative Mode} to \textit{Terminal-Access Mode} only when the chaser is geometrically prepared for a safe final approach.
This transition is triggered when the following two conditions are satisfied:
\begin{enumerate}
    \item \textbf{Proximity:} The chaser--target distance $d$ is smaller than the threshold
    \begin{equation}
    d_{\mathrm{thres}} = 1.5\,r_{\mathrm{safe}}.
    \end{equation}
    \item \textbf{Alignment:} The angular deviation $\Delta\phi$ from the docking-face normal direction is smaller than a prescribed threshold $\phi_{\mathrm{max}}$.
\end{enumerate}
The angular threshold $\phi_{\mathrm{max}}$ is analytically determined so that corner collision between the two spacecraft does not occur during the transition.
These conditions ensure that the terminal approach corridor becomes available only when the chaser is sufficiently close to the target and properly aligned.

The resulting KOZ constraint is represented as a state-dependent geometric constraint function:
\begin{equation}
g(\bm{x}_{\mathrm{chaser}},\bm{x}_{\mathrm{target}}) \ge 0,
\label{eq:koz_constraint}
\end{equation}
which is imposed as a hard safety constraint in both offline trajectory generation and online replanning.

\paragraph{Offline optimization problem}
The optimization variables are the state and input sequences
\begin{equation}
\bm{X}
=
\left\{
\bm{x}_0,\bm{x}_1,\dots,\bm{x}_N
\right\},
\quad
\bm{U}
=
\left\{
\bm{u}_0,\bm{u}_1,\dots,\bm{u}_{N-1}
\right\},
\label{eq:offline_state_input_sequences}
\end{equation}
defined over the discrete time horizon $k=0,1,\dots,N$.
The continuous-time dynamics in \eqref{eq:chaser_dynamics} are discretized using the forward Euler method as
\begin{equation}
\bm{x}_{k+1}
=
\bm{x}_k
+
f(\bm{x}_k,\bm{u}_k)\Delta t,
\quad
k=0,\dots,N-1.
\label{eq:offline_discrete_dynamics}
\end{equation}

The objective function is designed to generate a capture-feasible trajectory while suppressing excessive kinetic energy and control effort:
\begin{equation}
\begin{aligned}
J_{\mathrm{off}}
=&\;
w_{\mathrm{g}}
\left\|
\bm{x}_N-\bm{x}_{\mathrm{g}}(t_f)
\right\|^2  \\
&+
\sum_{k=0}^{N-1}
\left(
w_e E_{\mathrm{kin},k}
+
w_u
\left\|
\bm{u}_k
\right\|^2
\right)\Delta t ,
\end{aligned}
\label{eq:offline_cost}
\end{equation}
where $\bm{x}_{\mathrm{g}}(t_f)$ denotes the target-synchronized desired terminal state at the terminal time $t_f$.
The kinetic energy term is given by
\begin{equation}
E_{\mathrm{kin},k}
=
\frac{1}{2}m\left(v_{x,k}^2+v_{y,k}^2\right)
+
\frac{1}{2}I\omega_k^2.
\label{eq:kinetic_energy}
\end{equation}
The terminal-cost term promotes convergence to the target-synchronized docking position, while the remaining terms suppress excessive kinetic energy and control effort.
In contrast, the terminal attitude alignment is explicitly enforced as a hard equality constraint.
The KOZ constraint is also imposed as a hard safety constraint.

For a given terminal time $t_f$, the offline reference trajectory is obtained by solving the following nonlinear programming problem:
\begin{equation}
\begin{aligned}
\min_{\bm{X},\bm{U}} \quad
& J_{\mathrm{off}}
\\
\mathrm{s.t.} \quad
& \bm{x}_{k+1}
-
\left(
\bm{x}_k
+
f(\bm{x}_k,\bm{u}_k)\Delta t
\right)
=
\bm{0}
\\
& \hspace{33mm} (k=0,\dots,N-1),
\\
& \bm{x}_0
=
\bm{x}_{\mathrm{init}},
\\
& \theta_N
=
\theta_{\mathrm{goal}}(t_f),
\\
& \bm{u}_{\min}
\le
\bm{u}_k
\le
\bm{u}_{\max}
\quad
(k=0,\dots,N-1),
\\
& g\!\left(
\bm{x}_{\mathrm{chaser},k},
\bm{x}_{\mathrm{target},k}
\right)
\ge
0
\quad
(k=0,\dots,N).
\end{aligned}
\label{eq:offline_nlp}
\end{equation}

The trajectory optimization problem is transcribed into a nonlinear programming problem and formulated using CasADi~\cite{andersson2019casadi}, which provides symbolic modeling and automatic differentiation. The resulting nonlinear programming problem is solved using IPOPT, which implements a primal-dual interior-point filter line-search algorithm for large-scale nonlinear programming~\cite{wachter2006ipopt}.
To obtain a terminal configuration synchronized with the target rotation, the terminal time $t_f$ is selected from multiple candidate values corresponding to a prescribed target attitude at capture.
In practical proximity operations, the desired capture attitude may be constrained by mission-level requirements, such as capture-interface accessibility, visibility of target features, or optical-navigation conditions.
For a target undergoing approximately periodic single-axis rotation, such a prescribed capture attitude recurs at discrete time opportunities separated by the target rotation period.
Therefore, the terminal-time candidates considered in this study represent admissible capture opportunities rather than a discretized approximation of a general free-final-time problem.
For each admissible terminal time, the corresponding fixed-time optimization problem is solved, and the feasible solution with the best objective value is adopted as the offline reference trajectory.

Because the offline reference is generated under nominal target motion and idealized state information, online replanning is introduced to accommodate deviations from these assumptions.

\subsection{Online Replanning of New Trajectory Candidates}
\label{subsec:online_replanning}
At each replanning instant $t_r$, online NMPC solves a finite-horizon candidate trajectory generation problem based on the latest predicted target motion.
The state and input definitions are the same as those used in the offline optimization.
For compact notation, let $\Delta t_{\mathrm{M}}$ denote the NMPC discretization step.

\paragraph{Dynamic terminal scheduling and horizon update}
The terminal goal of the online problem is recomputed from the latest target-state prediction.
Let $\theta_t^{\mathrm{cap}}$ denote the desired target attitude at which the final approach should be completed.
Using the current predicted target attitude and angular velocity, the scheduler estimates the dynamically scheduled terminal time
$t_{\mathrm{ref,end}}^{\mathrm{dyn}}(t_r)$.

The remaining time to this terminal condition is defined as
\begin{equation}
T_{\mathrm{rem}}^{\mathrm{dyn}}(t_r)
=
\max
\!\left(
0,\,
t_{\mathrm{ref,end}}^{\mathrm{dyn}}(t_r)
-
t_r
\right).
\label{eq:dynamic_remaining_time}
\end{equation}
The NMPC prediction horizon is then determined as
\begin{equation}
T_H(t_r)
=
\max
\!\left(
T_{\min}^{\mathrm{base}},
T_{\mathrm{rem}}^{\mathrm{dyn}}(t_r)
\right),
\label{eq:horizon_length}
\end{equation}
and the number of prediction steps is computed by
\begin{equation}
N(t_r)
=
\max
\!\left(
\left\lceil
\frac{
T_H(t_r)
}{
\Delta t_{\mathrm{M}}
}
\right\rceil,
N_{\min}
\right).
\label{eq:horizon_steps}
\end{equation}
The corresponding target-synchronized terminal position and attitude are denoted by
$\bm{p}_{\mathrm{g}}^{\mathrm{dyn}}(t_r)$ and $\theta_{\mathrm{g}}^{\mathrm{dyn}}(t_r)$, respectively.
In the following formulation, $N$ denotes $N(t_r)$ for notational simplicity.

With this design, the terminal time used in online optimization is not fixed to the simulation end time, but is dynamically updated according to the target-attitude alignment schedule.
When the predicted target attitude or angular velocity changes, $t_{\mathrm{ref,end}}^{\mathrm{dyn}}(t_r)$ is recomputed, and the NMPC horizon is automatically adjusted.

\paragraph{Delay-compensated initial condition}
Because online NMPC requires nonzero computation time, the state used as the initial condition of the optimization must be consistent with the time at which the computed input is applied. 
Therefore, the initial condition of the NMPC problem is forward-propagated to compensate for the solver delay.
Specifically, the delay-compensated initial state is defined as
\begin{equation}
\bm{x}_{0|r}
=
\bm{x}_{\mathrm{init}}(t_r),
\label{eq:nmpc_initial_state}
\end{equation}
where $\bm{x}_{\mathrm{init}}(t_r)$ is obtained by short-term prediction from the current chaser state.
The target state used for terminal-goal computation and KOZ constraints is also forward-propagated over the same delay time.

The delay time used for this prediction is given by
\begin{equation}
\Delta t_d
=
\max
\!\left(
\Delta t_{\mathrm{sim}},
\bar{t}_{\mathrm{solve}}
\right),
\label{eq:delay_time}
\end{equation}
where $\Delta t_{\mathrm{sim}}$ is the simulation time step and $\bar{t}_{\mathrm{solve}}$ is the exponential moving average of the NMPC solver time.

\paragraph{NMPC Trajectory Candidate Generation}
The NMPC objective function is defined as
\begin{equation}
\begin{aligned}
J_{\mathrm{NMPC}}
=&\;
q_p
\left\|
\bm{p}_{N|r}
-
\bm{p}_{\mathrm{g}}^{\mathrm{dyn}}(t_r)
\right\|^2
\\
&+
q_\theta
\mathrm{wrap}_{\pi}
\!\left(
\theta_{N|r}
-
\theta_{\mathrm{g}}^{\mathrm{dyn}}(t_r)
\right)^2
\\
&+
\sum_{k=0}^{N-1}
\left(
q_v E_{\mathrm{kin},k|r}
+
q_u
\left\|
\bm{u}_{k|r}
\right\|^2
\right)
\Delta t_{\mathrm{M}} .
\end{aligned}
\label{eq:nmpc_objective}
\end{equation}
Here, $q_p$, $q_\theta$, $q_v$, and $q_u$ are weighting coefficients, and $\mathrm{wrap}_{\pi}(\cdot)$ denotes angle wrapping to $[-\pi,\pi)$.

For compact notation, let $\bm{x}_{c,k|r}:=\bm{x}_{\mathrm{chaser},k|r}$ and $\hat{\bm{x}}_{t,k|r}:=\hat{\bm{x}}_{\mathrm{target},k|r}$.
Using the RK4 state-transition map $\Phi_{\mathrm{RK4}}(\cdot)$, the online NMPC problem is formulated as
\begin{equation}
\begin{aligned}
\min_{\bm{X}_r,\bm{U}_r} \quad
& J_{\mathrm{NMPC}}
\\
\mathrm{s.t.} \quad
& \bm{x}_{k+1|r}
=
\Phi_{\mathrm{RK4}}
\!\left(
\bm{x}_{k|r},
\bm{u}_{k|r},
\Delta t_M
\right)
\quad(k=0,\dots,N-1),
\\
& \bm{x}_{0|r}
=
\bm{x}_{\mathrm{init}}(t_r),
\\
& \bm{u}_{\min}
\le
\bm{u}_{k|r}
\le
\bm{u}_{\max}
\quad
(k=0,\dots,N-1),
\\
& g\!\left(
\bm{x}_{c,k|r},
\hat{\bm{x}}_{t,k|r}
\right)
\ge
0
\quad
(k=0,\dots,N).
\end{aligned}
\label{eq:nmpc_problem}
\end{equation}
The constraint $g(\cdot)\ge0$ represents the KOZ-based collision-avoidance condition.
By using an objective and constraint structure consistent with the offline optimization, the online NMPC generates candidate trajectories that remain compatible with the nominal offline planning framework.

\paragraph{Warm start and replanning schedule}
To improve solver convergence, the solution obtained at the previous replanning step is shifted and reused as the initial guess for the next solver call.
When the horizon length changes, the shifted solution is resized by truncating or extending the state and input sequences as necessary.
This warm-start strategy reduces the computational burden, especially when consecutive NMPC problems have similar optimal trajectories.

In addition, NMPC solves are executed only when replanning is allowed, with a fixed rest interval after each solver call.
These implementation strategies reduce the computational burden of online replanning while maintaining temporal consistency between the optimization problem, the current system state, and the dynamically updated target-motion prediction.

\subsection{Autonomous Selection of Reference Trajectory}
\label{subsec:autonomous_switching}

Each trajectory generated by the online replanning procedure in Section~\ref{subsec:online_replanning} is treated as a candidate reference.
Candidate adoption is evaluated only when the autonomous switching condition becomes active.
The currently active reference is retained unless degradation of terminal convergence or safety is detected and the candidate provides meaningful terminal-performance improvement.

The remaining time to the terminal time of the currently active reference is defined as
\begin{equation}
t_{\mathrm{rem}}(t)
=
\max
\!\left(
0,\,
t_f^{\mathrm{act}}-t
\right),
\label{eq:remaining_time}
\end{equation}
where $t_f^{\mathrm{act}}$ is the terminal time associated with the currently active reference.

The time required to reach the target-synchronized terminal goal is approximated by
\begin{equation}
\hat{t}_{\mathrm{req}}(t)
=
s_f
\sqrt{
\frac{2d_{\mathrm{goal}}(t)}
{a_{\max}}
},
\label{eq:required_time}
\end{equation}
where $d_{\mathrm{goal}}(t)$ is the current distance to the terminal goal, $a_{\max}$ is the effective translational acceleration limit, and $s_f>1$ is a safety factor.
The temporal reachability margin is then defined as
\begin{equation}
\Delta t_{\mathrm{margin}}(t)
=
t_{\mathrm{rem}}(t)
-
\hat{t}_{\mathrm{req}}(t).
\label{eq:reachability_margin}
\end{equation}

The autonomous switching condition becomes active when temporal urgency, insufficient reachability margin, terminal proximity, or predicted collision risk is detected.
This condition is denoted by
\begin{equation}
\mathcal{H}_{\mathrm{active}}
=
\mathcal{C}_{\mathrm{time}}
\lor
\mathcal{C}_{\mathrm{margin}}
\lor
\mathcal{C}_{\mathrm{near}}
\lor
\mathcal{C}_{\mathrm{col}} ,
\label{eq:handover_trigger}
\end{equation}
where $\mathcal{C}_{\mathrm{time}}$, $\mathcal{C}_{\mathrm{margin}}$, $\mathcal{C}_{\mathrm{near}}$, and $\mathcal{C}_{\mathrm{col}}$ denote the time, reachability-margin, terminal-proximity, and collision-risk conditions, respectively.
The collision-risk condition is evaluated by predicting whether the currently active reference leads to physical collision over a near horizon.

When $\mathcal{H}_{\mathrm{active}}$ is true, the latest NMPC candidate trajectory is evaluated for adoption.
Let $e_{\mathrm{term}}^{\mathrm{act}}$ denote the predicted terminal error of the currently active reference, and let $e_{\mathrm{term}}^{\mathrm{cand}}$ denote that of the candidate trajectory.
The candidate trajectory is adopted when
\begin{equation}
\begin{aligned}
\mathcal{A}_{\mathrm{cand}}
=
&
\left(
e_{\mathrm{term}}^{\mathrm{cand}}
\le
\gamma
e_{\mathrm{term}}^{\mathrm{act}}
\right)
\lor
\left(
e_{\mathrm{term}}^{\mathrm{cand}}
\le
e_{\mathrm{term}}^{\mathrm{act}}
-
\varepsilon_{\mathrm{abs}}
\right),
\end{aligned}
\label{eq:candidate_adoption}
\end{equation}
where $0<\gamma<1$ is a relative-improvement factor and $\varepsilon_{\mathrm{abs}}>0$ is a minimum absolute-improvement threshold.

The candidate-adoption rule provides a direct analytical property of the switching mechanism.
Because $0<\gamma<1$ and $\varepsilon_{\mathrm{abs}}>0$, an accepted candidate satisfies 
\begin{equation}
e_{\mathrm{term}}^{\mathrm{cand}}
<
e_{\mathrm{term}}^{\mathrm{act}},
\label{eq:terminal_improvement_property}
\end{equation}
for any nonzero active-reference terminal error.
Therefore, each accepted reference switch guarantees an improvement in the predicted terminal-performance metric relative to the currently active reference.
Furthermore, switching decisions are evaluated only at discrete replanning instants separated by a finite rest interval, thereby preventing arbitrarily fast reference switching during the finite-duration maneuver.
 
In this way, candidate generation and candidate adoption are explicitly separated, and the currently active reference is retained unless the autonomous switching condition is satisfied and the candidate provides meaningful terminal performance improvement.

\subsection{Trajectory Tracking with on/off Thruster Actuation}
\label{subsec:onoff_thruster}
The trajectory generation framework described above provides continuous-valued force and torque commands.
However, practical spacecraft propulsion systems often consist of discrete on/off thrusters~\cite{zaberchik2019_samson_coldgas}.
Therefore, the desired continuous wrench is converted into executable binary thruster commands~\cite{johansen2013_control_allocation_survey}.

Let $\bm{x}_{\mathrm{ref}}(k)$ and $\bm{x}(k)$ denote the reference and actual chaser states at time step $k$, respectively.
The tracking error for feedback control is defined as
\begin{equation}
\bm{e}(k)
=
\bm{x}_{\mathrm{ref}}(k)
-
\bm{x}(k)
=
\begin{bmatrix}
e_x & e_y & e_\theta & e_{v_x} & e_{v_y} & e_\omega
\end{bmatrix}_k^{\top}.
\label{eq:thruster_tracking_error}
\end{equation}

The desired wrench is generated by combining the feedforward wrench from the reference trajectory and a PD feedback term:
\begin{equation}
\bm{w}_{\mathrm{des}}(k)
=
\bm{w}_{\mathrm{ff}}(k)
+
\begin{bmatrix}
K_{p,P}e_x(k)+K_{d,P}e_{v_x}(k)
\\ 
K_{p,P}e_y(k)+K_{d,P}e_{v_y}(k)
\\
K_{p,A}e_\theta(k)+K_{d,A}e_\omega(k)
\end{bmatrix},
\label{eq:desired_wrench}
\end{equation}
where
$\bm{w}_{\mathrm{des}}
=
[F_{x,\mathrm{des}},F_{y,\mathrm{des}},\tau_{\mathrm{des}}]^\top$.

Since thruster allocation is performed in the body-fixed frame, the translational force components are transformed using the current attitude angle $\theta_k$:
\begin{equation}
\bm{w}_{b,\mathrm{des}}(k)
=
\begin{bmatrix}
\bm{R}(\theta_k)^\top
\begin{bmatrix}
F_{x,\mathrm{des}}(k)\\
F_{y,\mathrm{des}}(k)
\end{bmatrix}
\\[1mm]
\tau_{\mathrm{des}}(k)
\end{bmatrix}.
\label{eq:body_wrench}
\end{equation}

The chaser is equipped with eight on/off thrusters.
Because each thruster generates a fixed thrust magnitude when activated, the duty-ratio vector is introduced as
\begin{equation}
\bm{\delta}(k)
=
\begin{bmatrix}
\delta_1 & \delta_2 & \cdots & \delta_8
\end{bmatrix}_k^{\top}
\in
[0,1]^8.
\label{eq:duty_ratio_vector}
\end{equation}
Let $\bm{B}\in\mathbb{R}^{3\times 8}$ be the control effectiveness matrix determined by the thruster positions and directions~\cite{servidia2005_spacecraft_thruster_allocation}.
The body-fixed wrench generated by the thruster set is expressed as
\begin{equation}
\bm{w}_b(k)
=
\bm{B}\bm{\delta}(k)F_{\mathrm{thr}},
\label{eq:thruster_wrench_model}
\end{equation}
where $F_{\mathrm{thr}}$ is the thrust magnitude of each thruster in the ON state.

The duty-ratio vector is obtained by solving the bounded least-squares problem
\begin{equation}
\begin{aligned}
\min_{\bm{\delta}(k)}
\quad
&
\left\|
\bm{B}\bm{\delta}(k)F_{\mathrm{thr}}
-
\bm{w}_{b,\mathrm{des}}(k)
\right\|^2
\\
\mathrm{s.t.}
\quad
&
0
\le
\delta_i(k)
\le
1,
\quad
i=1,\dots,8 .
\end{aligned}
\label{eq:thruster_allocation}
\end{equation}

The continuous duty ratios are converted into binary on/off commands using pulse-width modulation.
A thruster execution interval $\Delta t_{\mathrm{thr}}$ is introduced such that
\begin{equation}
\Delta t_{\mathrm{thr}}
<
\Delta t_{\mathrm{ctrl}},
\label{eq:thruster_execution_interval}
\end{equation}
where $\Delta t_{\mathrm{ctrl}}$ is the control interval.

Within each control interval, a normalized phase $\phi\in[0,1)$ is updated, and the binary command for the $i$-th thruster is determined by
\begin{equation}
\sigma_i(k,\phi)
=
\begin{cases}
1, & \phi < \delta_i(k),\\
0, & \phi \ge \delta_i(k),
\end{cases}
\label{eq:pwm_execution}
\end{equation}
where $\sigma_i=1$ and $\sigma_i=0$ indicate the ON and OFF states, respectively.
Thus, the assigned duty ratio is realized as the time-averaged firing ratio within each control interval.

\section{VALIDATION}
\label{sec:validation}
This section evaluates the proposed hybrid guidance framework in a planar free-floating environment using two simulation tools.
First, numerical model-based simulations, programmed in the Python language, are conducted to compare offline-only guidance with the proposed hybrid guidance, examine the effectiveness of autonomous switching against a plain online NMPC baseline, and evaluate statistical robustness over multiple conditions.
In these simulations, on/off thruster allocation is included, but the binary thruster commands are aggregated into an equivalent net force and torque over each control interval, and the chaser state is updated using the simplified planar dynamics.

Second, as a complementary validation step, a physics engine-based dynamic simulation is conducted.
In this simulation, the binary on/off thruster commands are directly applied as individual thruster forces at their mounting positions on the chaser, and the resulting rigid-body motion is computed by the MuJoCo~\cite{MuJoCo} physics engine.
The visual appearance of the chaser model in the MuJoCo simulation was adapted from a publicly available NASA Science 3D Resources CubeSat model~\cite{nasa_cubesat_1ru_generic}, while the dimensions, mass properties, thruster layout, and collision geometry were defined for the present simulation.
This final validation confirms that the guidance behavior demonstrated in the numerical simulations can also be reproduced under physics-based dynamics and discrete on/off thruster actuation.

\subsection{Simulation Setup}
\label{subsec:simulation_setup}
All simulations were conducted in a two-dimensional planar free-floating environment.
The chaser and target models follow the planar rigid-body formulation described in Section~\ref{subsec:mission_and_dynamics}.
This subsection summarizes the simulation conditions used for validation, while the guidance, switching, and thruster-control algorithms are those described in Section~\ref{sec:method}.



The common simulation conditions are summarized as follows.
\begin{itemize}
    \item the target is modeled as a square rigid body with a side length of $0.3~\mathrm{m}$;
    \item the initial position of the chaser is set to $(x_0,y_0)=(1.0,0.0)~\mathrm{m}$;
    \item under nominal conditions, the target center is fixed in the planar environment, while the target attitude evolves at a constant angular velocity of $\omega_t^{\mathrm{nom}}=0.1~\mathrm{rad/s}$;
    \item the offline reference trajectory is generated based on the nominal target-motion model;
    \item target-motion uncertainty is introduced as deviations from the nominal translational and rotational motion.
\end{itemize}


The chaser is equipped with eight on/off thrusters operated at a control frequency of $10~\mathrm{Hz}$ in both simulation environments.
In the Python-script-based numerical simulation, the resulting binary thruster commands are aggregated into an equivalent net force and torque over each control interval and applied to the simplified planar dynamics.
In the MuJoCo-based dynamic simulation, by contrast, the binary thruster commands are directly applied as individual thruster forces at their mounting positions on the chaser.

The perturbed target motion is represented as
\begin{equation}
\bm{v}_{t,k}
=
\bm{v}_{t}^{\mathrm{nom}}
+
\Delta\bm{v}_{t,k},
\qquad
\omega_{t,k}
=
\omega_t^{\mathrm{nom}}
+
\Delta\omega_{t,k},
\label{eq:perturbed_target_motion}
\end{equation}
where $\Delta\bm{v}_{t,k}$ denotes the translational-velocity perturbation and $\Delta\omega_{t,k}$ denotes the angular-velocity perturbation.
Depending on the simulation condition, these perturbation terms include bias, white-noise, deterministic rotational-deviation, and random-walk components.
This formulation represents the mismatch between the target motion assumed in the offline trajectory design and the actual target motion used in the simulation.

The weighting coefficients used in the offline trajectory optimization were fixed as
\begin{equation}
w_g = 100,\quad w_e = 2,\quad w_u = 10.
\label{eq:offline_weights_validation}
\end{equation}
These weights were selected empirically so that terminal accuracy and control-effort suppression have comparable contributions to the total cost.
They were kept fixed throughout the validation to maintain consistency among the compared cases.

For the online NMPC controller, the objective-function weights were fixed as
\begin{equation}
q_p=250,
\qquad
q_{\theta}=25,
\qquad
q_v=2,
\qquad
q_u=1,
\label{eq:nmpc_weights_validation}
\end{equation}
where $q_p$, $q_{\theta}$, $q_v$, and $q_u$ denote the weights on position error, attitude error, velocity, and control effort, respectively.
These parameters were also kept fixed throughout the validation.

\subsection{Simulation Results}
\label{subsec:validation_results}
The validation results are presented in three parts.
First, the limitation of offline-only planned trajectory tracking is examined under target-motion uncertainty.
Second, the proposed hybrid trajectory control is evaluated under the same representative uncertainty condition, followed by analyses of autonomous switching, comparison with a plain online NMPC baseline, and statistical robustness over multiple case-study conditions.
Finally, the proposed method is validated in a MuJoCo-based physics simulation with on/off thruster dynamics.

\paragraph{Offline-only planned trajectory tracking under uncertainty}
\label{subsec:offline_limit}
\begin{figure}[t]
    \centering
    \includegraphics[width=\linewidth]{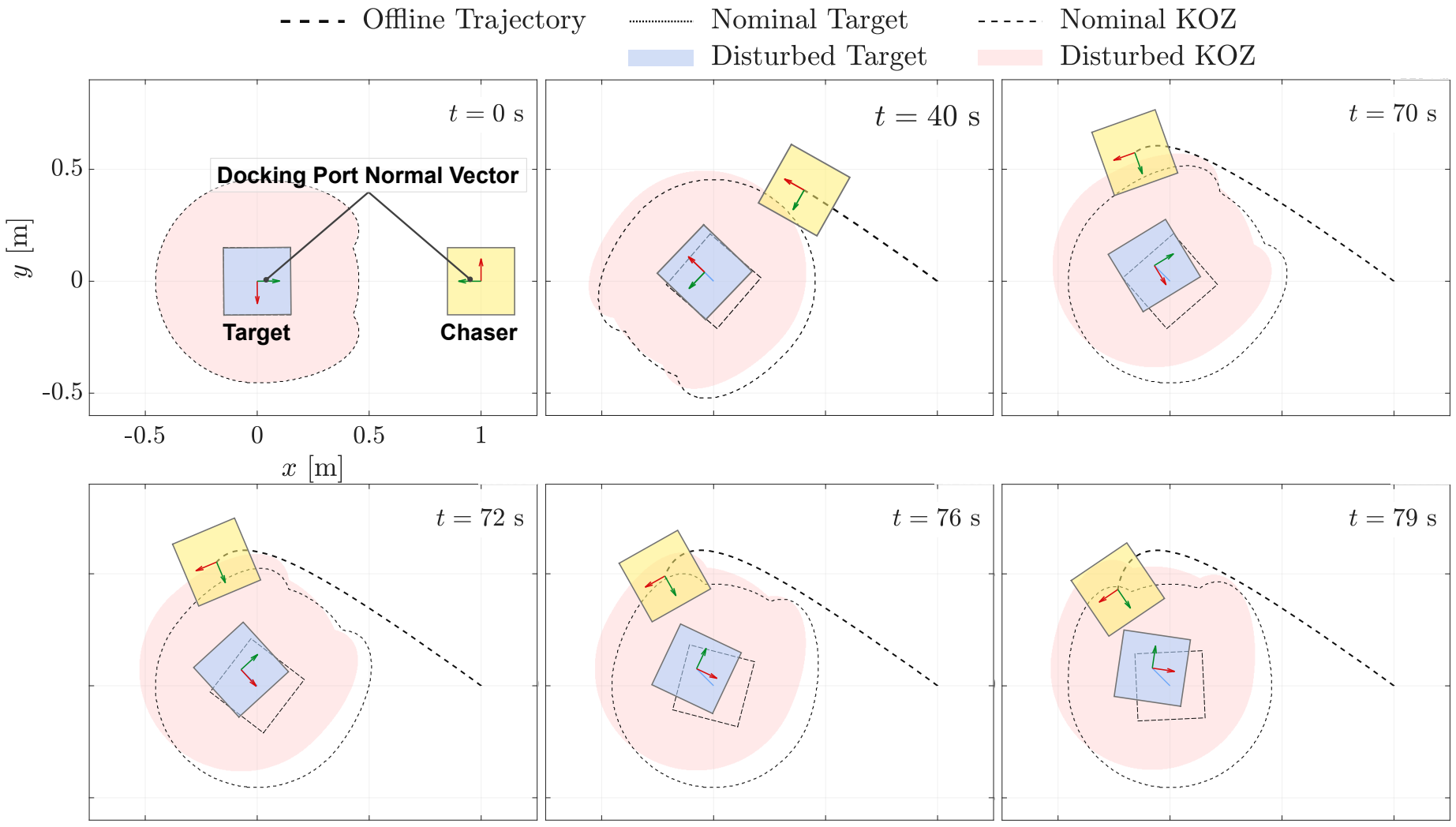}
    \caption{Offline-only guidance result under uncertain target motion, with time-sequential snapshots of the chaser and target poses at $t=0, 40, 70, 72, 76,$ and $79~\mathrm{s}$. The black dashed line represents the nominal target motion assumed in the offline optimization, whereas the actual target pose gradually deviates from this prediction. Under this accumulated mismatch, the chaser continues to follow the preplanned reference trajectory in the offline-only guidance, resulting not only in degraded terminal port-position accuracy and docking-face alignment but also in physical collision with the target at $t=79~\mathrm{s}$.}
    \label{fig:Result_offline_only_uncertain_trajectory}
\end{figure}
We first examine the limitation of offline-only planned trajectory tracking under target-motion uncertainty.
In this case, the chaser tracks the precomputed offline reference trajectory throughout the maneuver without online replanning or reference replacement.
The purpose of this comparison is to clarify how mismatch between the nominal target motion used in the offline design and the actual target motion affects the terminal approach.
For this representative uncertainty case, the target-motion perturbation parameters listed in \tab{tab:representative_uncertainty} were used.

\begin{table}[b]
\centering
\caption{Representative target-motion uncertainty parameters used for the offline-only and proposed-hybrid comparison.}
\label{tab:representative_uncertainty}
\begin{tabular}{lc}
\hline
Parameter & Value \\
\hline
Target $x$-velocity bias & $-1.0\times10^{-3}~\mathrm{m/s}$ \\
Target $y$-velocity bias & $ 1.0\times10^{-3}~\mathrm{m/s}$ \\
Target angular-rate white-noise perturbation & $1.0\times10^{-3}~\mathrm{rad/s}$ \\
Target angular-rate random-walk perturbation & $2.0\times10^{-4}~\mathrm{rad/s}/\sqrt{\mathrm{s}}$ \\
\hline
\end{tabular}
\end{table}

\fig{fig:Result_offline_only_uncertain_trajectory} shows the offline-only result under the representative uncertainty condition.
The black dashed line indicates the nominal target motion assumed during offline trajectory generation, whereas the actual target pose gradually deviates from this prediction as time progresses.
Although the chaser follows the precomputed approach path, the mismatch between the nominal and actual target motions accumulates during the maneuver.
As a result, both the terminal docking-port position accuracy and docking-face alignment significantly deteriorate compared with the nominal target-motion case.

In particular, intrusion into the KOZ evaluated with the ground-truth target motion is observed from around $t \approx 72~\mathrm{s}$.
This indicates that the safety geometry assumed during offline trajectory generation is no longer preserved once the target-motion mismatch becomes sufficiently large.
Eventually, the accumulated mismatch leads to physical contact with the target at $t=79~\mathrm{s}$.

These results show that the offline-optimized trajectory can provide a feasible approach under nominal target motion, but offline-only tracking is insufficient to preserve terminal consistency and safe approach behavior in the presence of target-motion uncertainty.
Therefore, online corrective replanning is required, especially in the terminal phase where small target-motion errors can strongly affect docking-port proximity and docking-face alignment.

\paragraph{Proposed hybrid trajectory control}
\label{subsec:hybrid_performance}
Next, the proposed hybrid guidance method is evaluated under the same target-motion uncertainty condition as in the offline-only case.
In the proposed framework, the chaser nominally tracks the offline reference trajectory, while online NMPC generates candidate trajectories based on updated target-state predictions.
The active reference is replaced by a candidate trajectory only when the autonomous switching logic determines that the candidate is beneficial for terminal performance or safety.

\begin{figure*}[t]
    \centering
    \includegraphics[width=\linewidth]{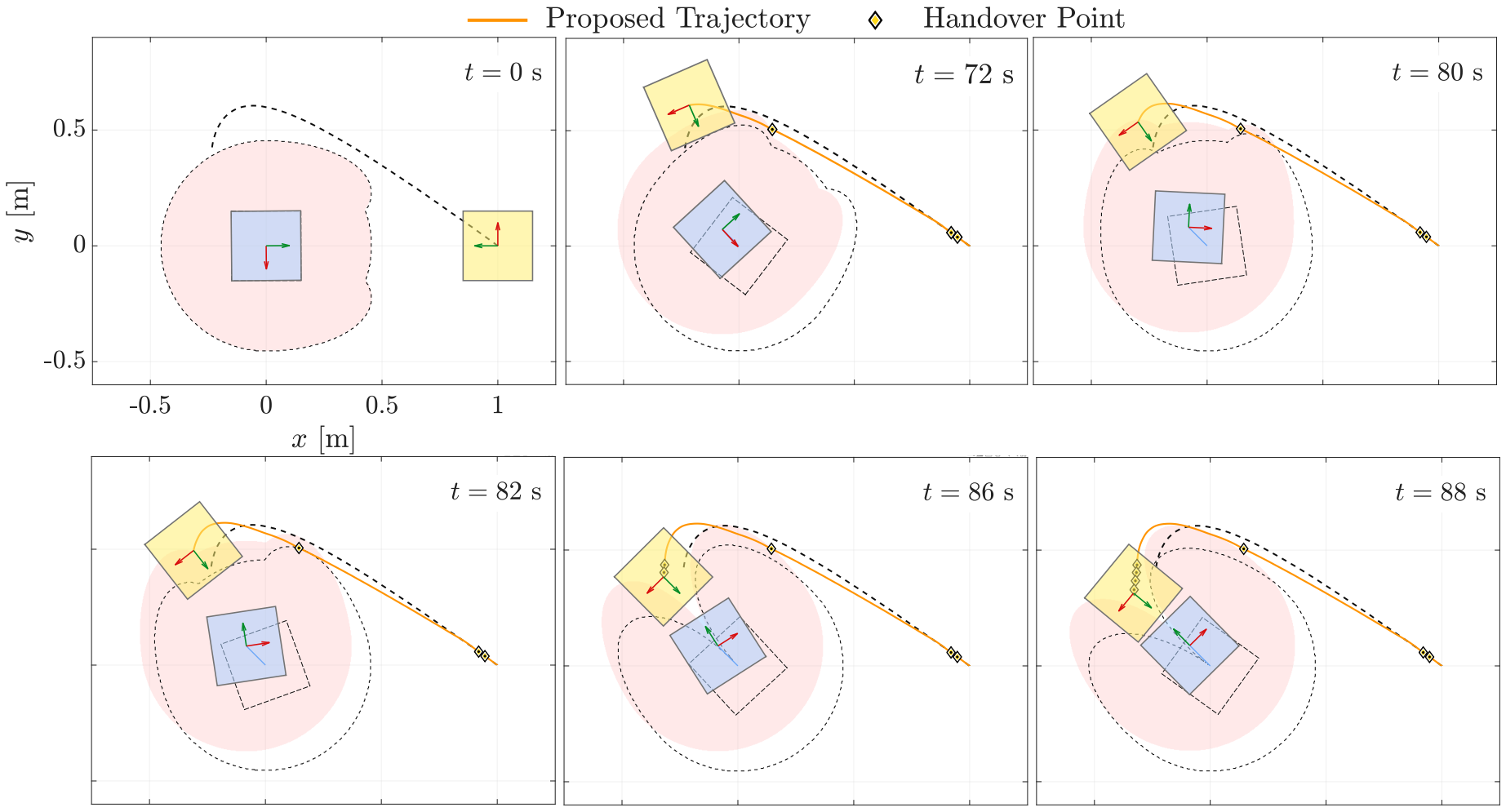}
    \caption{Time-sequential snapshots of the proposed hybrid guidance result under uncertainty at $t=0, 72, 80, 82, 86,$ and $88~\mathrm{s}$. The chaser first follows the offline reference trajectory and then modifies its approach path through online NMPC replanning in the terminal phase. The diamond marks indicate the switching points from the offline reference trajectory to the replanned trajectory. As a result, the proposed method achieves accurate terminal proximity to the target docking port while maintaining docking-face alignment and avoiding collision with the target.}
    \label{fig:hybrid_uncertain_trajectory}
\end{figure*}

\fig{fig:hybrid_uncertain_trajectory} shows the proposed hybrid guidance result under the representative uncertainty condition.
In the early phase of the maneuver, the chaser follows almost the same path as the offline reference trajectory.
A noticeable trajectory correction appears around $t=72~\mathrm{s}$, after which the chaser modifies its approach path through online NMPC replanning.
This behavior indicates that the proposed method preserves the offline-designed approach trajectory during most of the maneuver and introduces online correction only when it becomes necessary in the terminal phase.

As the maneuver proceeds, the mismatch between the nominal target-motion prediction and the actual target motion increases.
The proposed method compensates for this mismatch by updating the active reference based on the latest target-state prediction.
Compared with the offline-only case shown in Fig.~\ref{fig:Result_offline_only_uncertain_trajectory}, the proposed method avoids the progressive terminal mismatch and recovers both docking-port proximity and docking-face alignment.

In the representative case, the proposed method achieves a terminal port-position error with respect to the actual target of
$e_{\mathrm{port}} = 0.034~\mathrm{m}$, while the terminal alignment error is
$e_{\theta} = 5.88~\mathrm{deg}$.
This terminal port-position accuracy is comparable to that of the high-quality offline-optimized trajectory obtained under the nominal target-motion assumption.
Therefore, the proposed framework can recover, even under target-motion uncertainty, a level of terminal accuracy close to that achieved by the offline optimization under nominal conditions.

The preceding results show that direct tracking of the offline reference under perturbed target motion can lead to KOZ intrusion and contact with the target.
In contrast, the proposed method avoids the contact observed in the offline-only guidance and achieves safe terminal approach behavior while maintaining terminal accuracy comparable to the nominal offline-optimized case.

\vspace{\baselineskip}{\raggedright \bf Effectiveness of autonomous switching:}
The previous result confirms that online correction is effective under target-motion uncertainty.
However, this does not imply that every replanned trajectory should be adopted as the active reference.
This part therefore examines how the autonomous switching logic described in Section~\ref{subsec:autonomous_switching} works during online replanning.
The objective is to verify that the proposed logic suppresses unnecessary reference replacement while allowing beneficial trajectory updates.
In this validation, the relative and absolute improvement thresholds were set to
$\gamma=0.95$ and $\varepsilon_{\mathrm{abs}}=0.001$, respectively.

\begin{figure}
    \centering
    \includegraphics[width=0.8\linewidth]{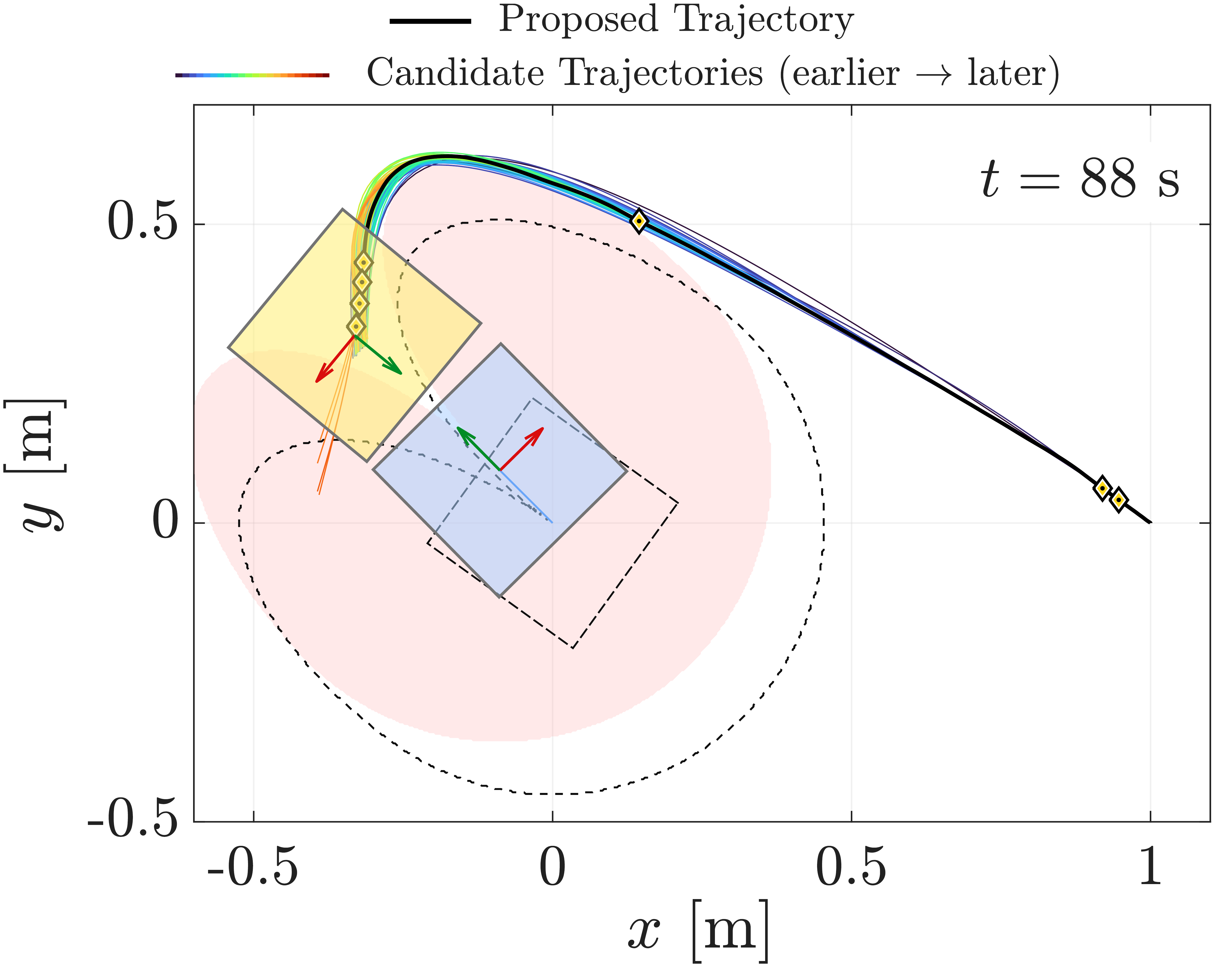}
    \caption{
    Final snapshot of the proposed hybrid guidance result under target-motion uncertainty at $t=88~\mathrm{s}$. 
    The black solid line denotes the executed trajectory obtained by the proposed method, while the time-gradient curves represent representative candidate trajectories generated by online NMPC, with the color progression indicating earlier-to-later replanning steps. 
    Yellow diamond markers denote the accepted switching points.
    }
    \label{fig:switching_candidate_trajectories}
\end{figure}

\fig{fig:switching_candidate_trajectories} shows the candidate trajectories generated by online NMPC together with the executed trajectory selected by the autonomous switching logic.
Although online NMPC repeatedly generates candidate trajectories, only a limited number of them are adopted as the active reference.
When the switching condition is not active, or when a candidate trajectory does not provide meaningful terminal-performance improvement, the current active reference is retained.
In contrast, when the switching condition is active and the candidate trajectory is judged to be beneficial, the active reference is updated to the replanned trajectory.
This behavior confirms that candidate trajectory generation and reference replacement are explicitly separated in the proposed framework.

\vspace{\baselineskip}{\raggedright \bf Comparison with plain online NMPC:}
To further clarify the role of selective candidate adoption, a comparison was conducted against a plain online NMPC baseline.
In the plain online NMPC baseline, the offline trajectory is used only as the initial warm-start trajectory.
After that, whenever a new feasible NMPC trajectory is generated, it is unconditionally adopted as the active reference.
Thus, this baseline does not include the autonomous candidate-selection mechanism used in the proposed method.

\begin{figure}[t]
    \centering
    \includegraphics[width=0.9\linewidth]{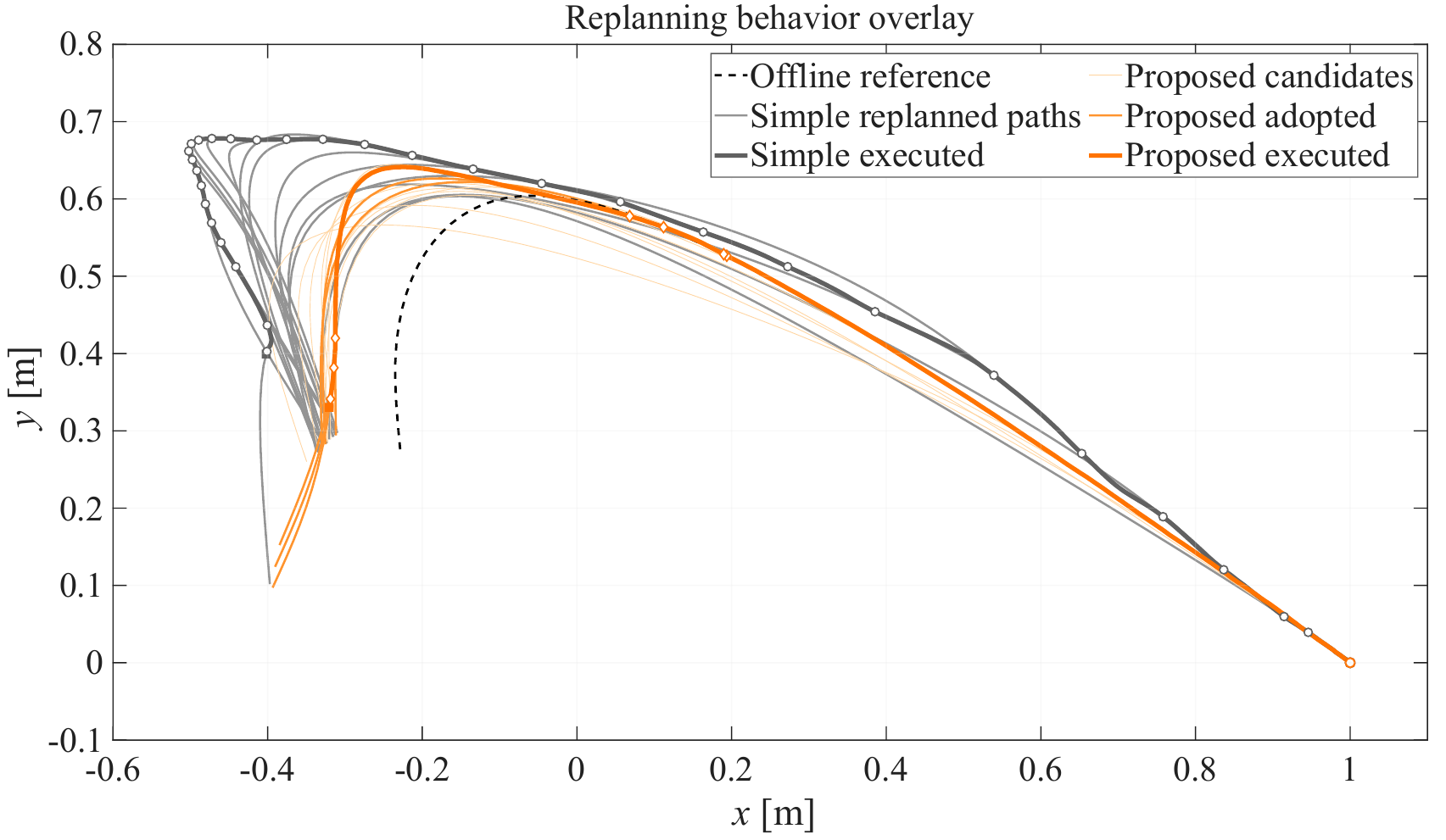}
    \caption{
    Diagnostic comparison of replanning behavior between plain online NMPC and the proposed method under target-motion uncertainty.
    In plain online NMPC, every feasible NMPC solution is unconditionally adopted as the active reference trajectory.
    In the proposed method, NMPC-generated trajectories are treated as candidates and are adopted only when the autonomous switching logic determines that they provide meaningful terminal-performance improvement.
    }
    \label{fig:simple_vs_proposed_replanning}
\end{figure}

\fig{fig:simple_vs_proposed_replanning} compares the replanning behavior of the plain online NMPC baseline and the proposed method.
In the plain online NMPC case, the active reference is overwritten whenever a new feasible trajectory is generated.
Under target-motion uncertainty, the predicted terminal docking-port position can vary at each replanning instant because it is recomputed from the updated target-state prediction.
As a result, unconditional reference replacement can make the commanded approach behavior overly sensitive to small variations in the predicted terminal state.

In contrast, the proposed method selectively adopts NMPC-generated candidate trajectories through the autonomous switching logic.
This suppresses unnecessary reference replacement while preserving the corrective capability of online NMPC.

\begin{table}[b]
\centering
\caption{
Summary of the comparison between plain online NMPC and the proposed method.
$L$ is the executed path length, $\eta_L$ is the detour ratio, $e_{\mathrm{term}}$ is the terminal docking-port error, and $I_F$ is the applied force impulse.
}
\label{tab:plain_nmpc_comparison}
\renewcommand{\arraystretch}{1.15}
\setlength{\tabcolsep}{3.2pt}
\footnotesize
\begin{tabular}{lcccc}
\hline
Method &
$L$ [m] &
$\eta_L$ &
$e_{\mathrm{term}}$ [mm] &
$I_F$ [N$\cdot$s] \\
\hline
Plain NMPC &
1.992 &
1.366 &
7.50 &
6.31 \\
Proposed &
1.759 &
1.293 &
1.93 &
5.09 \\
\hline
\end{tabular}
\normalsize
\end{table}

\tab{tab:plain_nmpc_comparison} summarizes the comparison.
In the plain online NMPC baseline, every newly generated feasible trajectory was adopted as a trajectory update, whereas the proposed method adopted only 7 updates.
Despite the smaller number of adopted updates, the proposed method achieved a shorter path length, a lower detour ratio, a smaller terminal error, and a smaller applied force impulse.

Additional tests under more demanding conditions, such as lower available thrust or slower target rotation, also showed cases in which the plain online NMPC baseline exhibited divergent replanning behavior.
These observations suggest that online replanning alone does not necessarily guarantee stable terminal guidance under target-motion uncertainty.
The proposed method improves terminal accuracy and trajectory efficiency by selectively adopting beneficial candidate trajectories, thereby combining the adaptability of online NMPC with the stability of autonomous candidate selection.

\vspace{\baselineskip}{\raggedright \bf Statistical robustness:}
The preceding results demonstrate the effectiveness of the proposed method in representative uncertainty cases.
To further evaluate whether the proposed hybrid guidance framework maintains reliable performance over a broader range of conditions, statistical robustness was examined through multiple case-study simulations.
The analysis includes variations in approach direction, maximum thrust, disturbance intensity, terminal angular mismatch, and random seeds.
The case-study conditions are summarized in \tab{tab:robustness_condition_summary}.

\begin{table*}[t]
\centering
\caption{Summary of robustness evaluation case studies.}
\label{tab:robustness_condition_summary}
\renewcommand{\arraystretch}{1.18}
\setlength{\tabcolsep}{5pt}
\footnotesize
\begin{tabular}{@{}p{0.20\textwidth}p{0.25\textwidth}p{0.25\textwidth}p{0.24\textwidth}@{}}
\hline
Parameter & {\it Case study 1} & {\it Case study 2} & {\it Case study 3} \\
\hline
Main sweep &
Approach angle and maximum thrust &
Disturbance level &
Target rotation-scale mismatch \\
Approach angle &
$0^\circ$--$315^\circ$; $45^\circ$ step &
$135^\circ$ &
$135^\circ$ \\
Maximum thrust &
$0.03$--$0.30~\mathrm{N}$; $0.03~\mathrm{N}$ step &
$0.03~\mathrm{N}$ &
$0.03~\mathrm{N}$ \\
Disturbance level &
Mid &
None, Slight, Low, Mid, High &
Mid \\
Nominal target rotation scale &
$1.0$ &
$1.0$ &
$1.0$ \\
Actual target rotation scale &
$1.0$ &
$1.0$ &
Varied \\
Random seeds &
$0$--$19$ &
$0$--$19$ &
$0$--$19$ \\
\hline
\end{tabular}
\normalsize
\end{table*}

\begin{table}[b]
\centering
\caption{Definition of target-motion disturbance levels used in case study 2.}
\label{tab:disturbance_level_definition}
\renewcommand{\arraystretch}{1.15}
\setlength{\tabcolsep}{4pt}
\footnotesize
\begin{tabular}{@{}p{0.13\columnwidth}p{0.50\columnwidth}p{0.29\columnwidth}@{}}
\hline
Level & Parameter & Value \\
\hline
None &
Target-motion disturbance &
No disturbance \\
\hline
Slight &
Disturbance intensity &
Half of the Low level \\
\hline
&
Translational-velocity perturbation &
$3\sigma=0.5~\mathrm{mm/s}$ \\
Low &
Angular-rate perturbation &
$3\sigma=0.05~\mathrm{deg/s}$ \\
&
Angular random-walk perturbation &
Final $3\sigma=0.5^\circ$ \\
\hline
&
Translational-velocity perturbation &
$3\sigma=1.0~\mathrm{mm/s}$ \\
Mid &
Angular-rate perturbation &
$3\sigma=0.10~\mathrm{deg/s}$ \\
&
Angular random-walk perturbation &
Final $3\sigma=1.0^\circ$ \\
\hline
&
Translational-velocity perturbation &
$3\sigma=2.0~\mathrm{mm/s}$ \\
High &
Angular-rate perturbation &
$3\sigma=0.20~\mathrm{deg/s}$ \\
&
Angular random-walk perturbation &
Final $3\sigma=2.0^\circ$ \\
\hline
\end{tabular}
\normalsize
\end{table}

\vspace{\baselineskip}\noindent\textit{Case study 1: Approach-direction dependence}
\begin{figure}[t]
    \centering
    \includegraphics[width=0.7\linewidth]{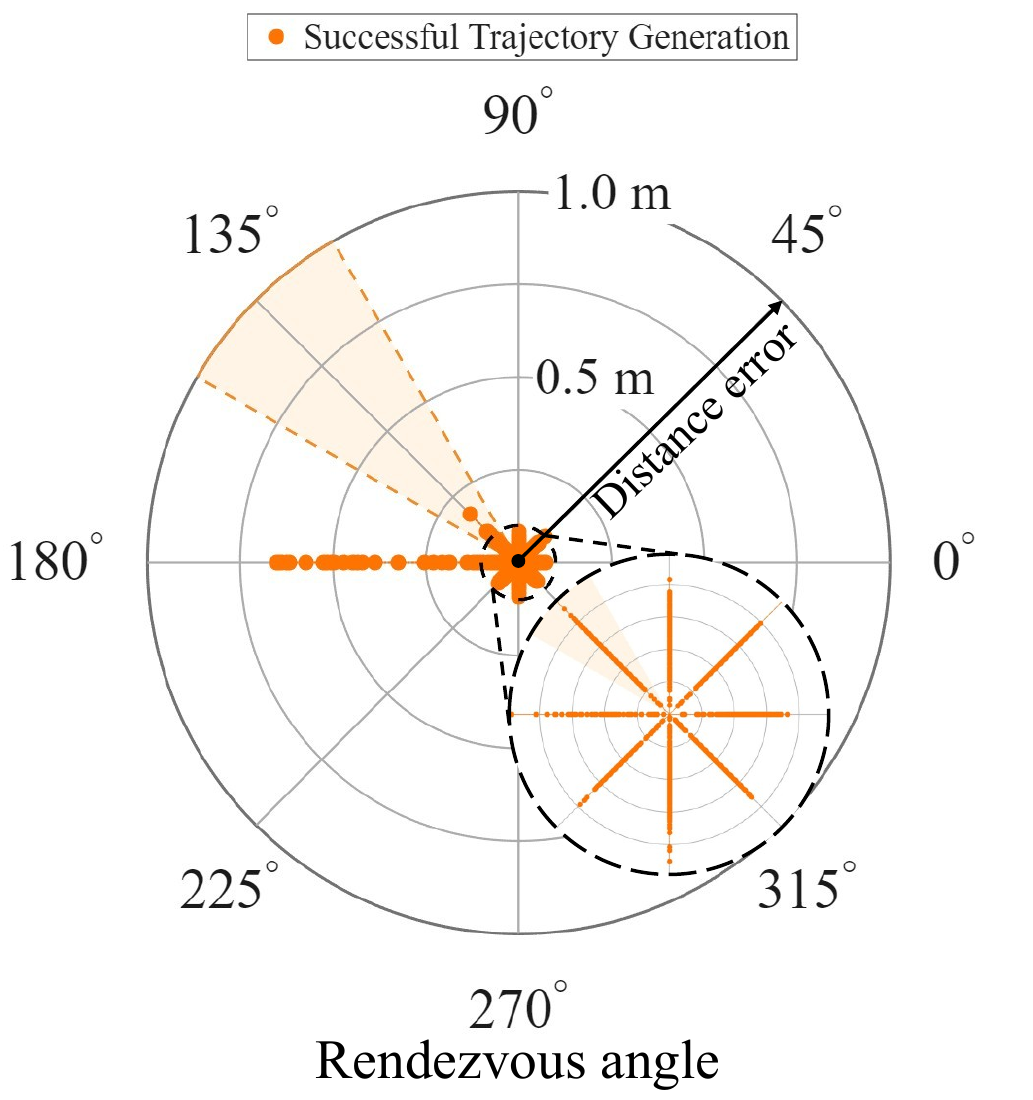}
    \caption{
    Terminal distance error distribution in case study 1.
    The radial coordinate represents the final distance error, while the angular coordinate represents the rendezvous angle.
    The shaded sector indicates the approximate target motion direction, and the dashed circle denotes the $0.10~\mathrm{m}$ reference tolerance.
    To improve the visibility of the terminal accuracy near the target, an enlarged view of the region within $0.10~\mathrm{m}$ is overlaid.
    }
    \label{fig:case1}
\end{figure}

The first case study evaluates the terminal-position accuracy for different approach directions under varying thrust authority.
For each approach direction and maximum-thrust setting, an offline-optimized trajectory with comparable nominal terminal accuracy was generated in advance.
The maximum thrust was varied from $0.03$ to $0.30~\mathrm{N}$ with a step of $0.03~\mathrm{N}$, and 20 random seeds were used for each condition, as summarized in \tab{tab:robustness_condition_summary}.
The same target-motion uncertainty parameters as those listed in \tab{tab:representative_uncertainty} were then applied in the simulation.

\fig{fig:case1} shows the terminal distance error distribution obtained in case study 1.
For most approach directions, the terminal error remains within $0.10~\mathrm{m}$.
However, the terminal performance slightly deteriorates around the $135^\circ$ approach direction.
This direction approximately overlaps with the target translational-motion direction induced by the velocity perturbation, and the target-motion uncertainty therefore has a relatively strong influence on the terminal configuration.
In addition, the $180^\circ$ approach direction, which corresponds to the direction behind the target relative to the initial chaser position, shows a larger degradation in terminal performance.

It should be noted that \fig{fig:case1} includes only the trials that converged without mid-course collision.
Mid-course collisions were observed at the $90^\circ$, $135^\circ$, and $180^\circ$ approach directions.
The corresponding excluded-trial ratios, computed over all maximum-thrust settings and random seeds for each approach direction, were $6.0\%$ at $90^\circ$, $30.0\%$ at $135^\circ$, and $52.5\%$ at $180^\circ$.
These results indicate that approach geometry has a significant influence on the robustness of terminal guidance performance, even when the nominal offline trajectories have comparable terminal accuracy.

\vspace{\baselineskip}\noindent\textit{Case study 2: Disturbance-intensity dependence}
\begin{figure*}[t]
    \centering
    \includegraphics[width=1.0\linewidth]{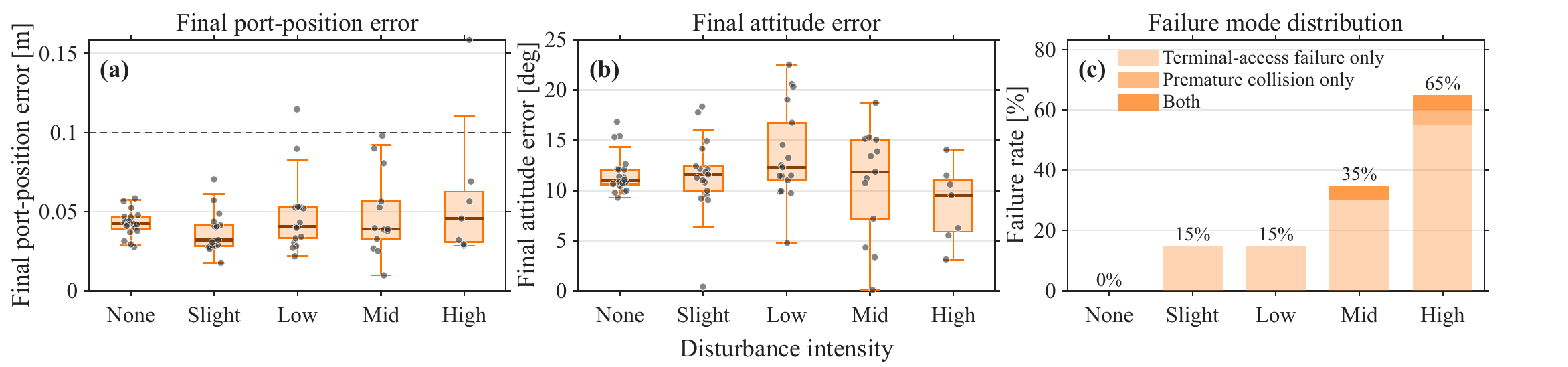}
    \caption{
    Robustness against disturbance intensity in case study 2.
    The disturbance level is varied from None to High.
    (a) and (b) show the final port-position and absolute final attitude errors, respectively, computed from non-failure runs.
    (c) shows the failure-mode distribution computed over all runs, distinguishing terminal-access failure, premature collision, and their simultaneous occurrence.
    }
    \label{fig:case2_1}
\end{figure*}
\begin{figure*}[t]
    \centering
    \includegraphics[width=1.0\linewidth]{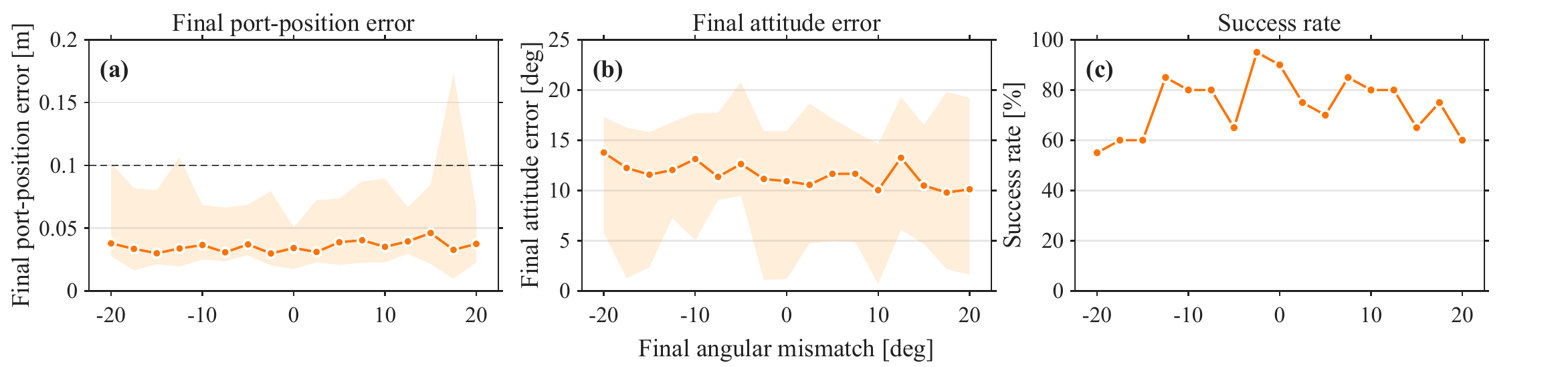}
    \caption{
    Robustness against angular mismatch in case study 3.
    (a) and (b) show the final port-position error and the absolute final attitude error, respectively, computed from non-failure runs.
    The solid line indicates the median value, and the shaded region represents the percentile range.
    (c) shows the success rate computed over all runs.
    Positive angular mismatch corresponds to a counterclockwise deviation from the nominal final attitude.
    }
    \label{fig:case2_2}
\end{figure*}

The next case study evaluates the sensitivity of the proposed method to disturbance intensity under a low-thrust condition.
The approach angle and maximum thrust were fixed at $135^\circ$ and $0.03~\mathrm{N}$, respectively.
The disturbance level was varied from None to High according to the definition in \tab{tab:disturbance_level_definition}, and the terminal port-position error, terminal attitude error, and failure modes were evaluated.
All disturbance terms listed in \tab{tab:disturbance_level_definition} are perturbations applied to the actual target motion and do not represent sensor measurement noise or navigation-estimation errors.
In this evaluation, the terminal-error statistics were computed from non-failure runs, whereas the failure-mode distribution was computed over all runs.

\fig{fig:case2_1} shows the robustness against disturbance intensity.
As the disturbance level increases, the final port-position error generally tends to increase, and the dispersion of the terminal error becomes larger.
For the final attitude error, the Mid and High disturbance cases do not necessarily show larger errors than the Low case in the plotted successful trials.
This is because panels (a) and (b) show only non-failure runs; failed trials are excluded from the error statistics.
Therefore, the error distributions should be interpreted together with the failure-mode distribution shown in panel (c).
As shown in panel (c), the overall failure rate increases from $0\%$ in the disturbance-free case to $65\%$ in the High disturbance case.
The failure-mode decomposition shows that terminal-access failure is the dominant failure mode over the investigated disturbance range, while premature collision occurs only under the more severe disturbance conditions.
In particular, under the Slight disturbance condition, three of the 20 trials were classified as failures, corresponding to a failure rate of $15\%$; all three were terminal-access failures, and no premature collision occurred.
These results indicate that increasing disturbance intensity progressively reduces the ability of the guidance framework to satisfy the prescribed terminal-approach conditions under the considered low-thrust and approach-geometry setting.

\vspace{\baselineskip}\noindent\textit{Case study 3: Terminal angular-mismatch dependence}

The last case study evaluates robustness against terminal angular mismatch under a low-thrust condition.
The maximum thrust was fixed at $0.03~\mathrm{N}$, and the terminal angular mismatch was varied over positive and negative deviations from the nominal final attitude.
For each mismatch condition, the final port-position error, final attitude error, and success rate were evaluated.
The terminal-error statistics were computed from non-failure runs, whereas the success rate was computed over all runs.

\fig{fig:case2_2} shows the robustness against terminal angular mismatch.
The median final port-position error remains below the $0.10~\mathrm{m}$ reference tolerance for most mismatch conditions.
In addition, no clear performance asymmetry is observed between positive and negative angular mismatches.
This behavior is consistent with the proposed replanning formulation, in which the terminal condition and prediction horizon are dynamically updated according to the predicted target attitude.
The final attitude error also remains within a comparable range for positive and negative mismatch signs, although the percentile range becomes wider for some large mismatch cases.
The success rate remains relatively high around small-to-moderate mismatch values, while it decreases for some larger mismatch conditions.
These results show that the proposed method has a certain tolerance to terminal angular mismatch, while large mismatch values can reduce the success rate and increase the variability of terminal accuracy.

As an additional sensitivity check on the initial separation, the proposed framework was evaluated from an initial distance of $1.5~\mathrm{m}$, corresponding to a $50\%$ increase from the baseline condition, without retuning the guidance, control, or switching parameters.
A feasible offline reference was successfully generated, and the nominal terminal approach was completed without premature collision.
Under multiple realizations of the representative target-motion uncertainty in Table~\ref{tab:representative_uncertainty}, all trials also reached the terminal phase without premature collision, although some trials did not satisfy the prescribed terminal-access angular criterion.
These results demonstrate that the proposed framework is not restricted to the specific $1.0~\mathrm{m}$ initial condition, while indicating that terminal synchronization becomes increasingly demanding as the maneuver duration increases.

Overall, these case-study results extend the validation beyond a single representative scenario.
They demonstrate the terminal-guidance performance of the proposed hybrid framework under a range of uncertain conditions while also identifying operating conditions that can limit successful terminal approach.
In particular, the results clarify that approach geometry, disturbance intensity, available thrust authority, terminal angular mismatch, and initial separation jointly influence the feasibility and robustness of the terminal maneuver.

\paragraph{Simulation with on/off thruster dynamics}
\label{subsec:mujoco_sim}
Finally, the proposed hybrid offline–online trajectory control framework is implemented in a MuJoCo-based dynamic simulation, which examines whether the proposed guidance behavior can also be reproduced in a physics-based rigid-body simulation environment with discrete on/off thruster actuation.

At each control update, the current chaser and target states obtained from the MuJoCo simulation were fed back to the guidance module, and the online NMPC replanning and autonomous switching logic were executed during the simulation.
The resulting continuous force and torque commands were converted into binary commands for eight on/off thrusters operated at $10~\mathrm{Hz}$.
Unlike the simplified Python simulation, these binary thruster commands were directly applied as individual thruster forces at their mounting positions on the chaser, and the resulting rigid-body motion was computed by the MuJoCo physics engine.
\begin{figure*}[t]
    \centering
    \begin{minipage}[t]{0.32\linewidth}
        \includegraphics[width=\linewidth]{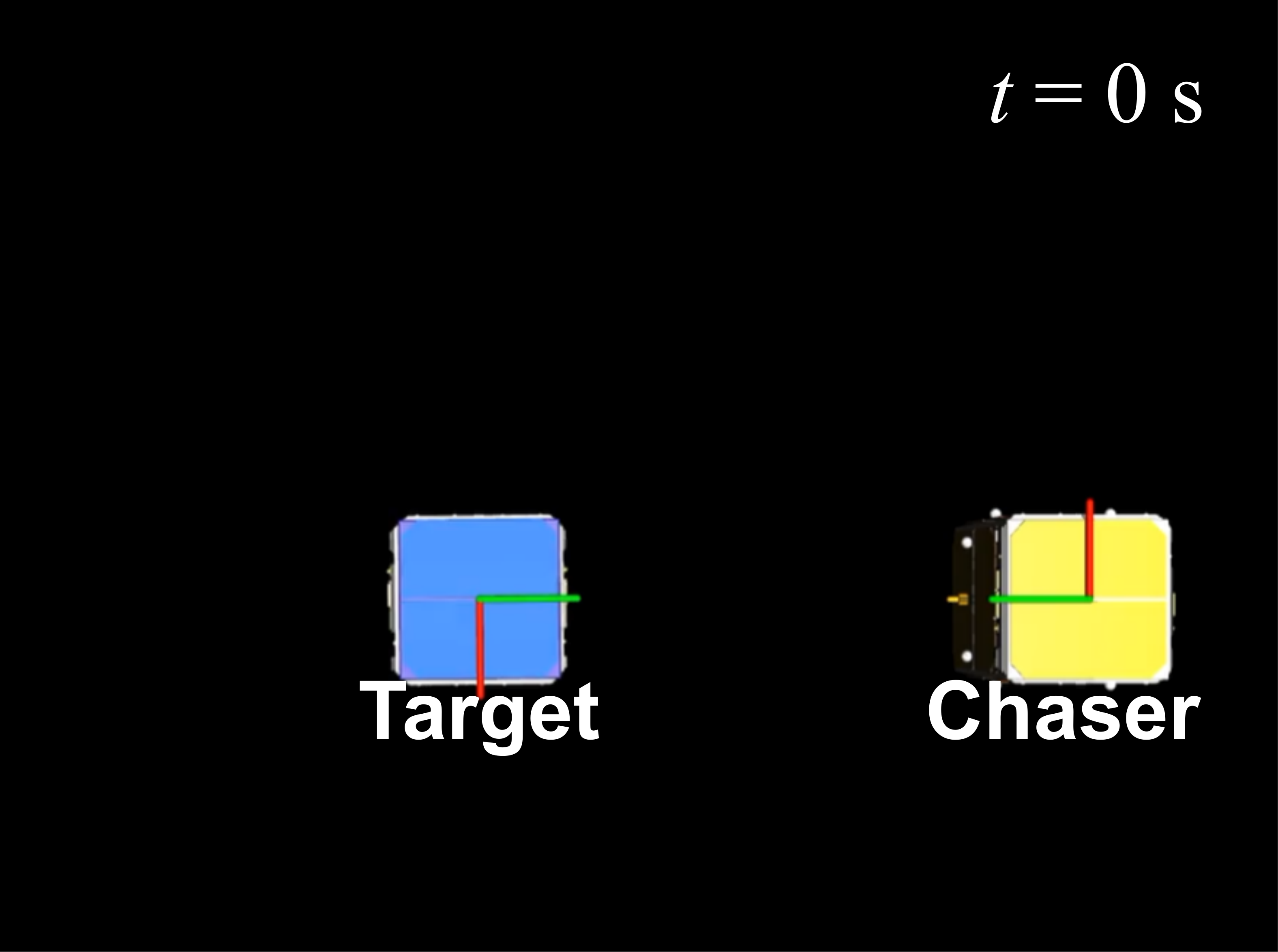}
    \end{minipage}
    \hfill
    \begin{minipage}[t]{0.32\linewidth}
        \includegraphics[width=\linewidth]{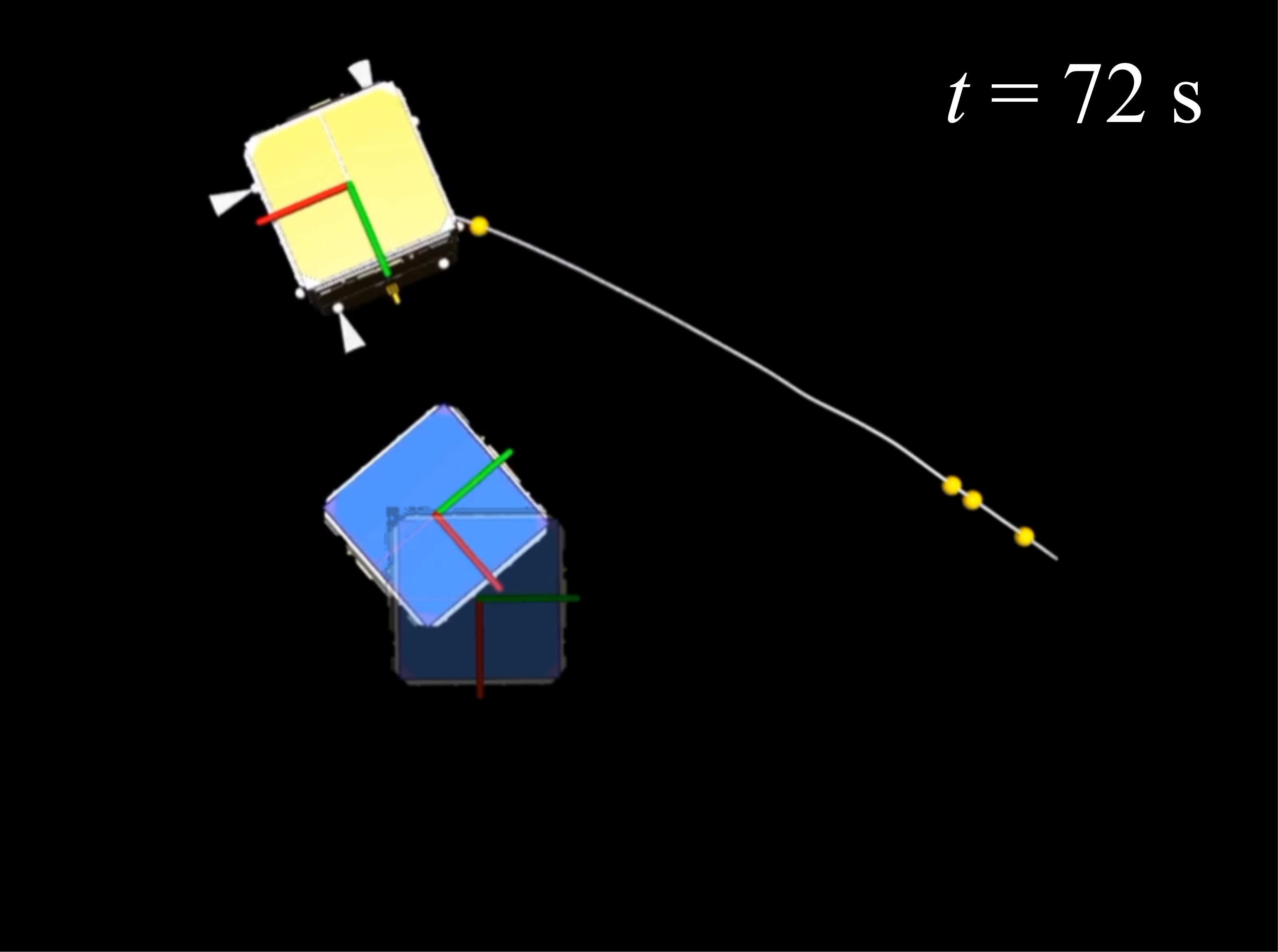}
    \end{minipage}
    \hfill
    \begin{minipage}[t]{0.32\linewidth}
        \includegraphics[width=\linewidth]{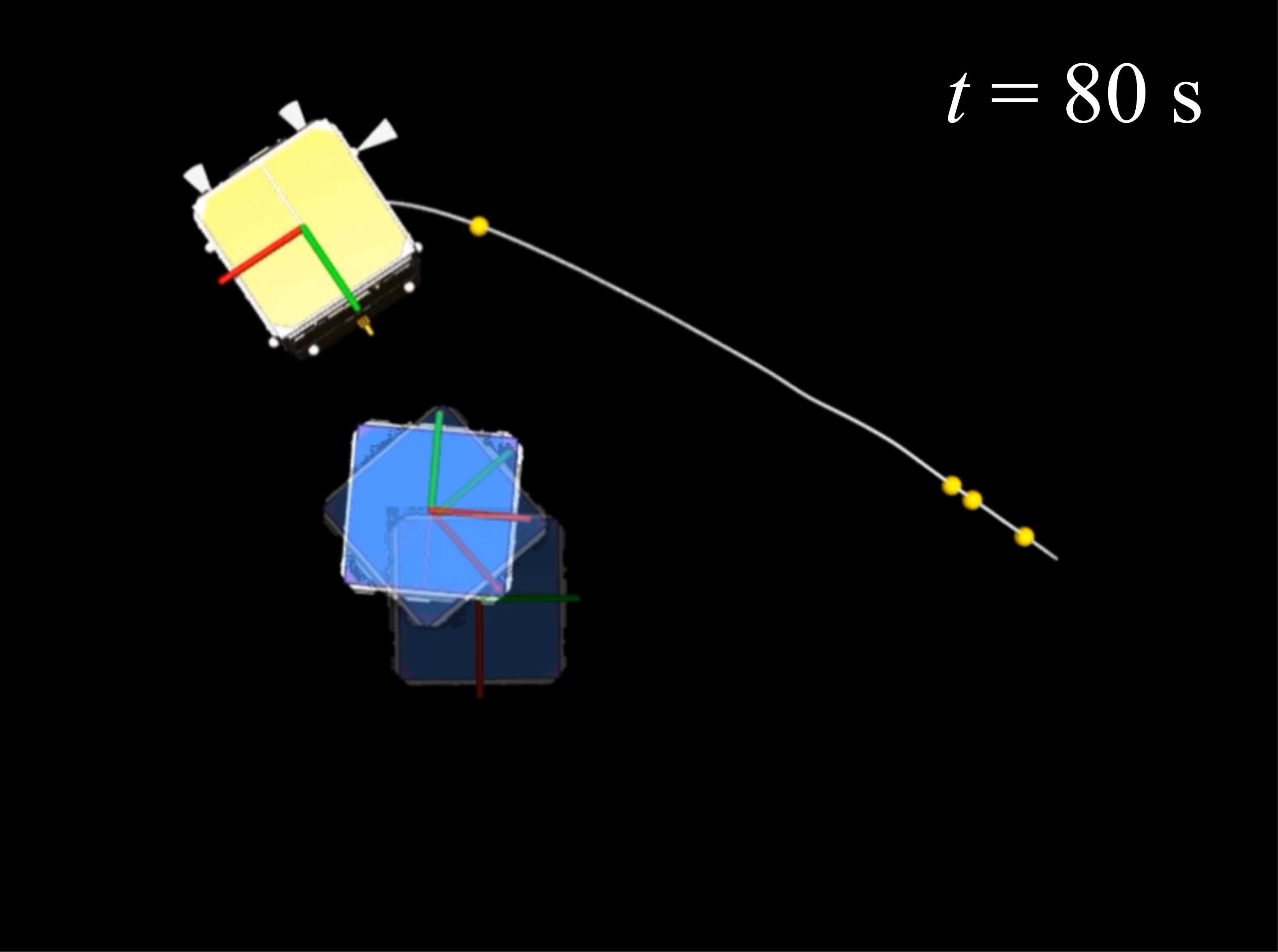}
        \vspace{-3mm}
    \end{minipage}
    
    \begin{minipage}[t]{0.32\linewidth}
        \includegraphics[width=\linewidth]{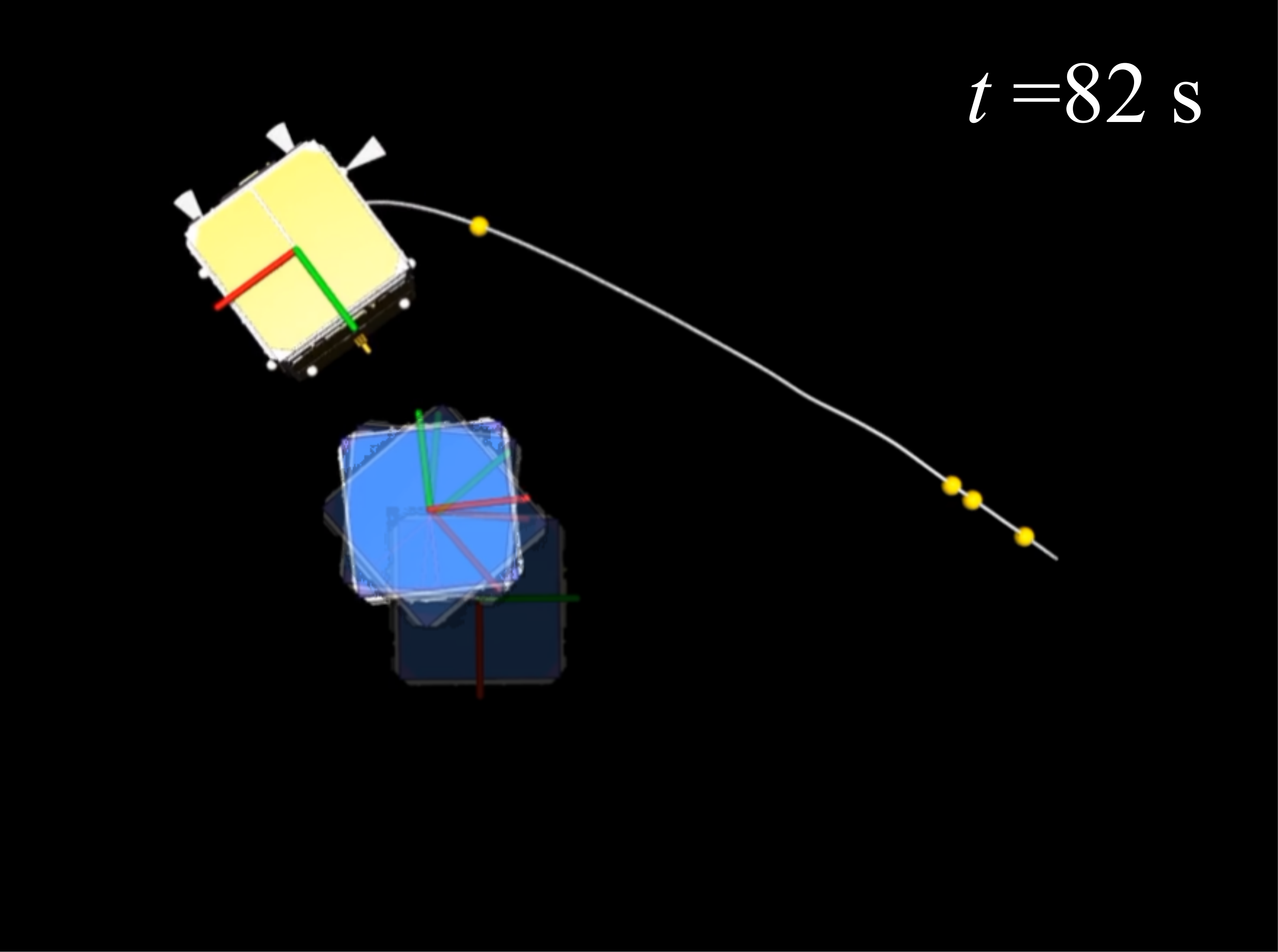}
    \end{minipage}
    \hfill
    \begin{minipage}[t]{0.32\linewidth}
        \includegraphics[width=\linewidth]{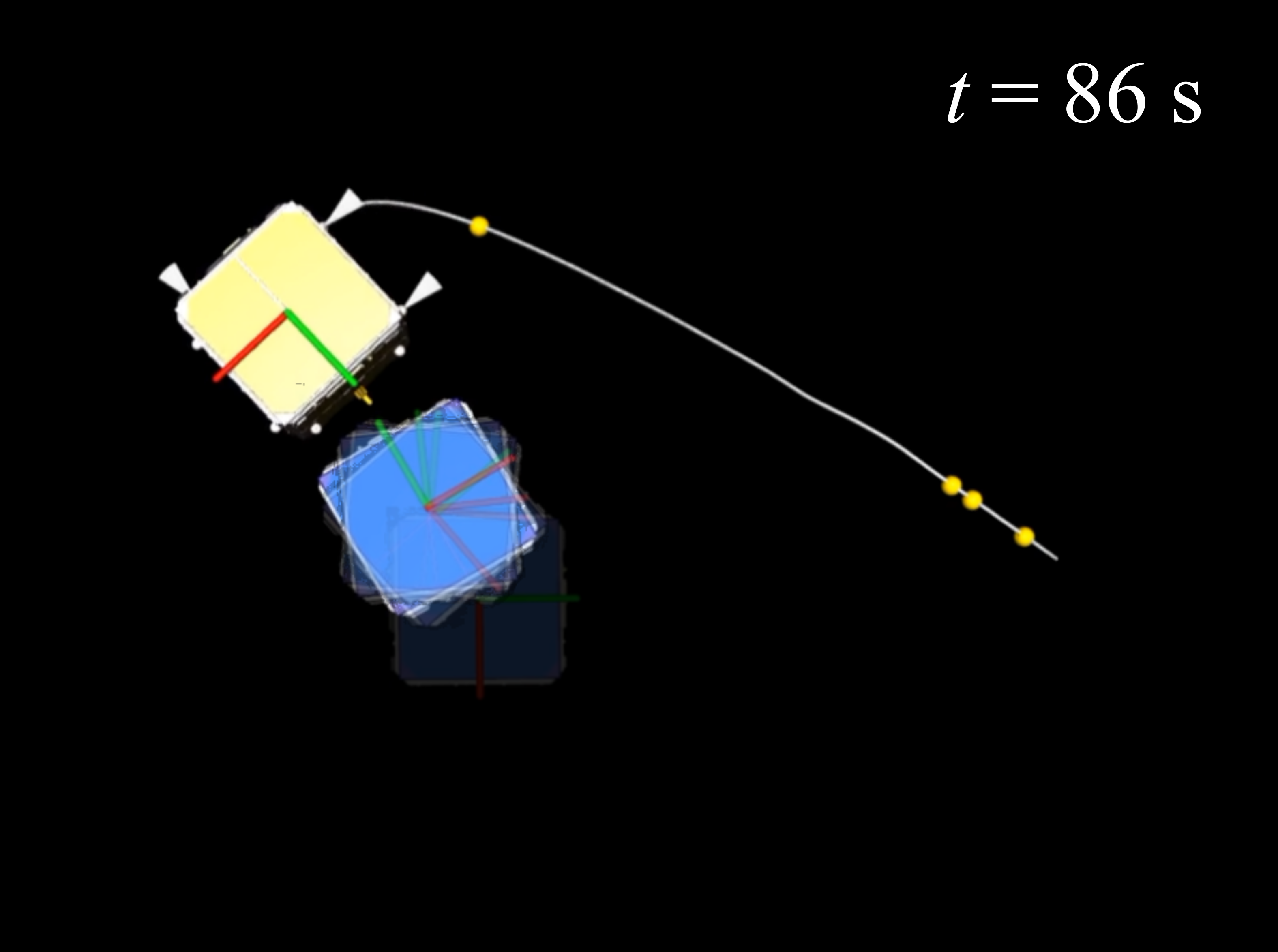}
    \end{minipage}
    \hfill
    \begin{minipage}[t]{0.32\linewidth}
        \includegraphics[width=\linewidth]{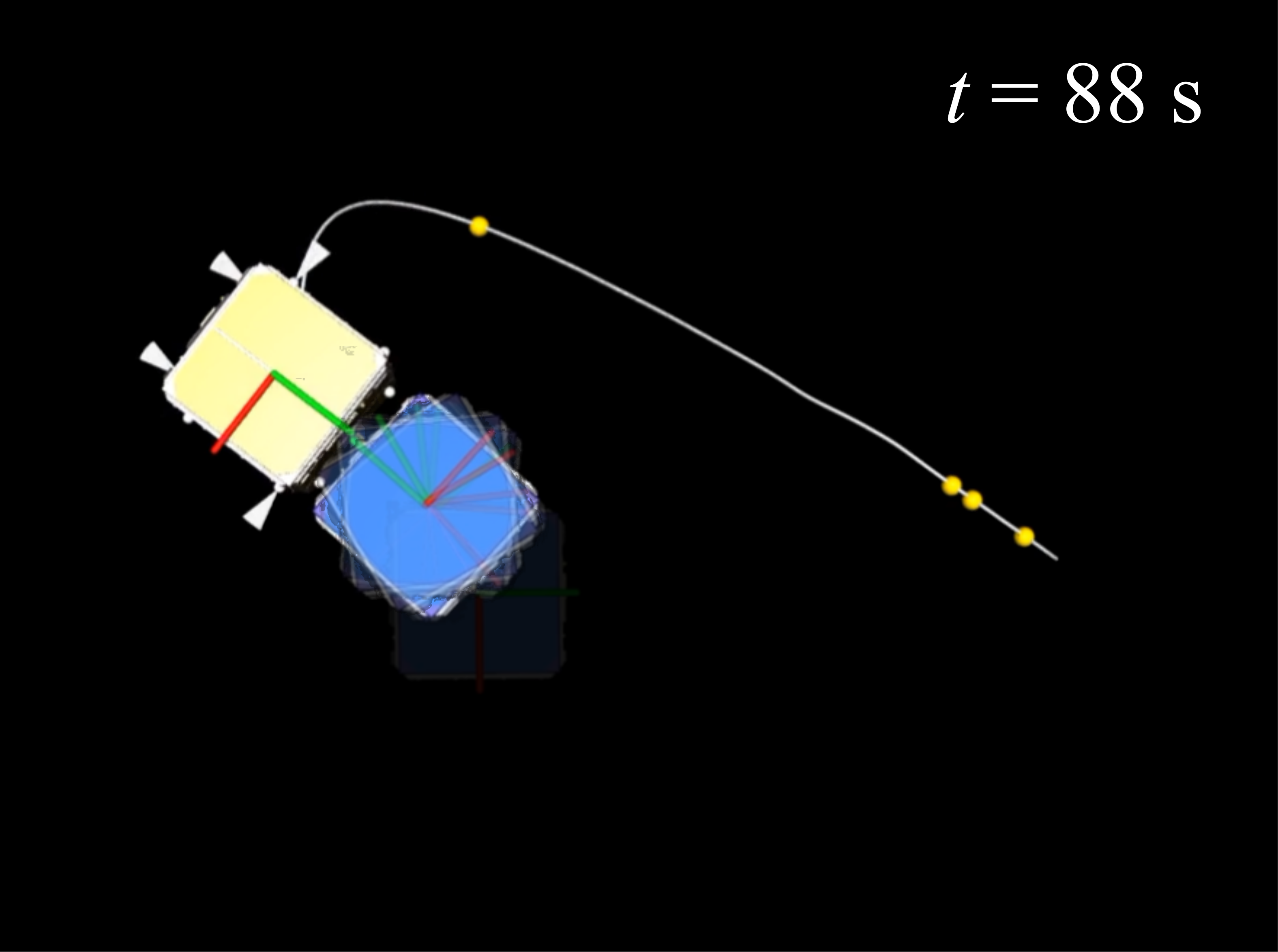}
    \end{minipage}
    \caption{
    Time-sequential snapshots of the proposed hybrid guidance result in the MuJoCo dynamic simulation at $t=0, 72, 80, 82, 86,$ and $88~\mathrm{s}$. The white line represents the chaser trajectory, and the yellow dots represent the switching points from the offline reference trajectory to the replanned trajectory. The white cones visible in some snapshots indicate the on/off thrusters mounted on the chaser that are activated at the corresponding instants. The result demonstrates that the proposed method, first validated in the numerical simulation, remains effective in a physics-based dynamic simulation environment.
    }
    \label{fig:hybrid_mujoco_trajectory}
\end{figure*}

\begin{figure}[t]
    \centering
    \includegraphics[width=0.8\linewidth]{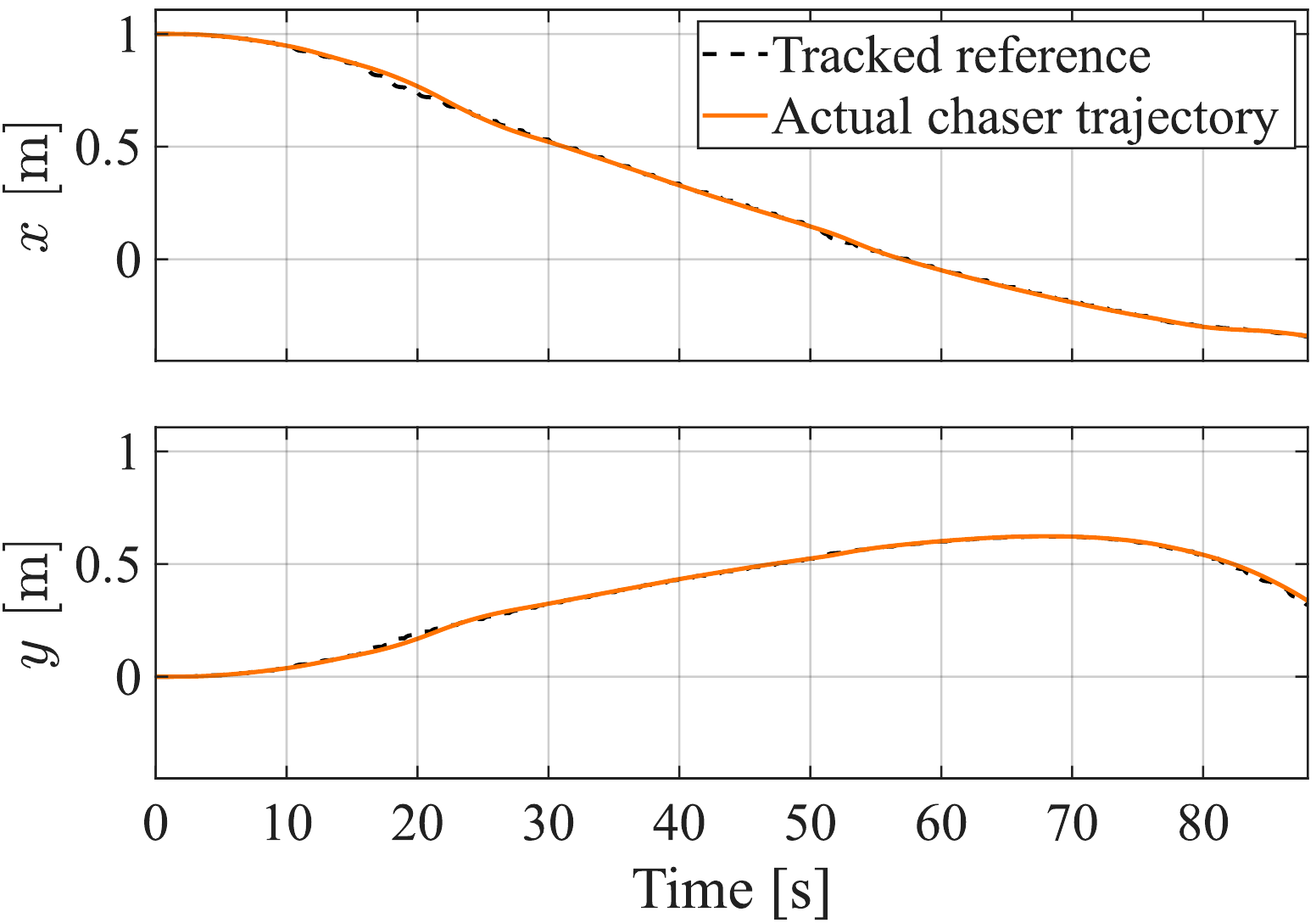}
    \caption{
    Tracking behavior under on/off thruster actuation in a representative MuJoCo dynamic simulation case.
    The upper and lower panels show the time histories of the $x$- and $y$-positions, respectively.
    The dashed black line represents the tracked reference trajectory, and the solid orange line represents the actual chaser trajectory updated by the discrete on/off thruster commands.
    }
    \label{fig:onoff_tracking_trajectory}
\end{figure}
\fig{fig:hybrid_mujoco_trajectory} shows the time-sequential snapshots of the proposed hybrid guidance result in the MuJoCo dynamic simulation.
As in the numerical simulation, the chaser first follows the offline reference trajectory and then modifies its approach path through online NMPC replanning after the autonomous switching logic activates the replanned trajectory.
The result shows that the chaser reaches the vicinity of the target docking port while maintaining the intended docking-face alignment and avoiding collision.

\fig{fig:onoff_tracking_trajectory} compares the tracked reference trajectory and the actual chaser trajectory realized under on/off thruster actuation.
The actual trajectory follows the selected reference trajectory closely in both the $x$- and $y$-directions throughout most of the maneuver.
Even around the trajectory-switching instants, no large tracking discontinuity is observed.
Small deviations caused by the binary nature of the thruster commands appear in the realized trajectory, but they do not significantly degrade the tracking behavior.

These results provide a complementary physics-based validation of the proposed hybrid guidance framework within the considered planar setting.
The selected offline or replanned trajectory can be tracked with sufficient accuracy even when the chaser motion is generated through physics-based rigid-body dynamics and binary on/off thruster forces applied at their mounting positions.
Therefore, the MuJoCo validation provides an additional step toward practical implementation with discrete spacecraft actuation systems.

\section{DISCUSSION}
\label{sec:discussion}
This section presents a comprehensive discussion of the proposed method from multiple perspectives, including its advantages, limitations, and future research directions. The following subsections address each topic in detail.
\subsection{Planar Formulation}
\label{subsec:discussion_planar_scope}
The present study focuses on a planar rendezvous scenario in order to clearly evaluate the fundamental behavior of the proposed hybrid guidance framework.
In this formulation, the target motion is modeled as a single-axis rotation within the approach plane, and the chaser guidance problem is described by planar translational motion and yaw rotation.
This setting enables a focused assessment of the interaction among the offline reference trajectory, online NMPC-based replanning, autonomous switching, and safety-constrained approach behavior without introducing the additional geometric complexity associated with full six-degree-of-freedom motion.

The planar formulation also has a practical interpretation in relation to the target class considered in this study.
As described in Section~\ref{subsec:mission_and_dynamics}, this study considers the final approach to large non-functional debris objects, such as spent upper stages and defunct spacecraft, as a representative scenario.
These objects are regarded as important removal targets because of their collision risk and their potential contribution to the long-term debris environment~\cite{liou2011adr}.
For such objects, previous spinning-motion assessment studies have investigated spin-axis orientation, spin-rate evolution, and flat-spin transition behavior~\cite{esa2022_tumbling_motion_assessment}.
Therefore, the two-dimensional scenario considered in this paper can be interpreted as a representative approximation for rendezvous with targets whose attitude motion is dominated by a single spin axis.

Extension to fully three-dimensional tumbling motion remains an important direction for future work.
In a general six-degree-of-freedom scenario, the target may rotate about multiple time-varying axes, and the safety geometry must be constructed in three-dimensional space while accounting for the target attitude, body geometry, and possible protruding components.
This extension increases the number of states, inputs, and constraints in both the offline trajectory optimization and the online NMPC problem.
In particular, the treatment of curved, nonconvex, or time-varying safety boundaries may require efficient approximation methods to preserve computational feasibility.
Accordingly, the applicability demonstrated in this study is limited to the defined planar terminal-approach segment.
Nevertheless, the core hybrid trajectory-management concept---namely, maintaining an offline-designed active reference while selectively adopting online-replanned candidate trajectories---is not inherently tied to the planar formulation.
The present formulation therefore provides a basis for extension to higher-dimensional guidance models and general three-dimensional target motion.

\subsection{Implementation and Computational Feasibility}
\label{subsec:discussion_implementation}
A practical feature of the proposed framework is that the chaser does not rely exclusively on online replanning throughout the entire approach.
The offline trajectory is used as the nominal tracking reference, whereas an online-optimized candidate trajectory is adopted only when the autonomous switching logic determines that the candidate is expected to improve the terminal approach performance.
This structure suppresses unnecessary replacement of the tracking reference trajectory and helps preserve the nominal approach behavior designed by the offline optimization.

This property is particularly relevant from an implementation perspective.
If the active reference trajectory were replaced at every replanning instant, the tracking path and the corresponding commanded motion could change frequently, even when the newly generated trajectory provides only marginal improvement.
Such frequent reference updates may complicate the downstream tracking and actuation process, especially when the commanded continuous wrench must be realized by discrete on/off thruster commands.
In contrast, the proposed switching mechanism allows online replanning to be used as a corrective function while avoiding indiscriminate updates of the active trajectory.

Nevertheless, the computational feasibility of the online NMPC remains an important implementation issue.
The required computation time depends on the prediction horizon, discretization interval, number of optimization variables, number of constraints, and the complexity of the safety-region model.
To quantitatively assess the computational burden of online replanning, the candidate-generation time was evaluated for different NMPC prediction horizons using 100 common replanning states sampled from the hybrid-guidance simulations.
The same states were evaluated for $N=10$, $20$, and $40$, while the other NMPC settings were kept unchanged.
The measured time includes delay compensation, target-state prediction, NMPC optimization, and candidate-trajectory construction.
Table~\ref{tab:nmpc_computation_time} summarizes the resulting computation times.
The results show that the computational cost increases substantially with the prediction horizon, highlighting the importance of selecting the horizon with consideration of online computational constraints.

\begin{table}[t]
\centering
\caption{Computation time of online NMPC candidate generation for different prediction horizons.}
\label{tab:nmpc_computation_time}
\begin{tabular}{ccccc}
\hline
$N$ & Horizon [s] & Mean [s] & P95 [s] & Max. [s] \\
\hline
10 & 10 & 0.028 & 0.104 & 0.176 \\
20 & 20 & 0.067 & 0.179 & 0.354 \\
40 & 40 & 0.434 & 1.267 & 1.501 \\
\hline
\end{tabular}
\end{table}

The proposed framework is designed with online implementation in mind by incorporating warm-started optimization, delay-compensated initialization, adaptive horizon management, and selective candidate adoption.
These mechanisms are intended to reduce unnecessary active-reference updates and help mitigate the computational and implementation burden of online replanning.
However, the present validation focuses on guidance performance and computational feasibility in simulation rather than flight-ready onboard real-time implementation.
A complete real-time assessment will require further evaluation of replanning frequency, deadline-miss behavior, and onboard processor constraints.

Another implementation issue is the gap between the continuous-valued control inputs used in trajectory optimization and the discrete actuation produced by on/off thrusters.
In the numerical simulation, the binary thruster commands are aggregated into an equivalent net force and torque over each control interval, whereas in the MuJoCo-based dynamic simulation, the individual on/off thruster forces are directly applied at their mounting positions on the chaser.
The consistency between these simulations indicates that the proposed guidance framework can be executed with discrete thruster commands in the considered planar setting.
However, hardware implementation will require further consideration of nonideal effects such as valve response delay, thrust magnitude uncertainty, actuator timing errors, sensor noise, and state-estimation errors.
Evaluation of these effects using a hardware-oriented experimental platform remains an important future step.

\subsection{Parameter Selection and Robustness}
\label{subsec:discussion_parameter}
The proposed framework contains several interpretable design parameters, including cost weights, prediction horizons, replanning intervals, safety margins, and autonomous switching thresholds.
These parameters make it possible to explicitly shape the behavior of the generated trajectory and the switching behavior of the guidance system.
For example, the designer can adjust the relative emphasis on terminal accuracy, control effort, safety margin, and replanning aggressiveness.
This interpretability is one of the advantages of the proposed model-based approach, because the resulting guidance behavior can be related to physically meaningful design choices.

At the same time, systematic parameter selection becomes important when applying the framework to a wide range of target motions, uncertainty levels, available thrust capabilities, chaser design parameters, and mission requirements.
Although manual tuning is useful for demonstrating the basic performance of the method, the selection of weights, horizons, and switching thresholds may influence the resulting trajectory characteristics, terminal performance, switching frequency, and collision-avoidance margin.
Therefore, improving the portability of the proposed framework requires a more systematic approach to parameter design and sensitivity evaluation.

One possible direction is to incorporate data-driven or learning-assisted techniques into the parameter design process.
For example, Bayesian optimization or other data-driven tuning methods could be used to assist in selecting cost weights, switching thresholds, replanning intervals, or warm-start strategies for a given class of target motions and operating conditions.
Importantly, such techniques do not need to replace the safety-critical trajectory optimization or constraint handling itself.
Rather, they can support the selection of parameters used in the model-based NMPC and autonomous switching logic, thereby improving portability while retaining the interpretability and constraint-handling capability of the model-based formulation.

The robustness evaluations in this paper are intended to characterize the operating envelope of the proposed guidance framework under variations in target-motion uncertainty, approach geometry, and available thrust authority, rather than to estimate mission-level or flight-level reliability under nominal operation.
The results indicate that the online candidate trajectory and autonomous switching logic can improve terminal alignment and recover terminal-approach performance when the offline reference trajectory alone becomes insufficient.
At the same time, the case-study results show that the feasibility of the terminal approach depends strongly on the operating condition.

In particular, the approach-direction sweep shows that the $135^\circ$ approach condition is relatively sensitive to the translational target-motion perturbation.
Under this geometry, an unexpected translational deviation may require a larger lateral detour around the keep-out region before the prescribed terminal-access condition can be recovered.
When the available thrust authority is limited, this additional corrective maneuver reduces the available margin for satisfying the terminal-access condition.
This behavior is consistent with the disturbance-intensity study, in which terminal-access failure becomes the dominant failure mode as the disturbance intensity increases, while premature collision occurs only under the more severe disturbance conditions.

These observations also provide useful implications for the design of terminal-approach mission scenarios.
The approach direction, expected target-motion uncertainty, and available thrust authority should be considered jointly when defining the terminal-approach operating condition.
Selecting an approach geometry that provides sufficient maneuvering margin and matching the available control authority to the expected disturbance level can increase the likelihood that the prescribed terminal conditions remain feasible.
Therefore, the robustness evaluations presented here can be used to inform the selection of terminal-approach conditions and the definition of an appropriate operating envelope for the proposed guidance framework.
The robustness studies presented in this paper primarily evaluate deviations from the nominal target-motion prediction within the adopted planar model.
Accordingly, they characterize the sensitivity and operating limits of the proposed guidance framework under the considered target-motion uncertainties, but do not constitute a comprehensive validation against structurally different high-fidelity translational and rotational truth dynamics.

Independent navigation and state-estimation uncertainties are also not modeled as separate sensor or estimator error channels in the present robustness simulations.
Accordingly, the reported results should be interpreted as an evaluation of robustness against target-motion prediction uncertainty rather than as a comprehensive assessment of navigation robustness.

Further robustness assessment under combined estimation, actuation, and modeling uncertainties remains an important next step.

\subsection{Toward Experimental Validation}
\label{subsec:discussion_experiment}
Although the proposed framework was evaluated through numerical and MuJoCo-based dynamic simulations, experimental validation remains an important step toward practical implementation.
The numerical simulations enable systematic evaluation under controlled uncertainty conditions, while the MuJoCo-based simulations provide a physics-based environment in which individual on/off thruster forces are applied at their mounting positions on the chaser.
These simulations support the feasibility of the proposed hybrid guidance framework in the considered planar setting.
However, simulation alone cannot fully capture hardware-related nonidealities that may affect the guidance, tracking, and actuation processes.

The planar formulation adopted in this study is particularly suitable for experimental validation using an air-floating testbed.
Such a testbed can reproduce low-friction planar translational motion and yaw rotation, which correspond well to the two-dimensional rendezvous scenario considered in this study.
Therefore, an air-floating robotic platform provides a meaningful next step for evaluating the proposed framework under physically realized conditions.

Experimental validation would enable the evaluation of practical effects that are difficult to fully capture in numerical simulations.
These effects include residual modeling errors, uncertainty in mass and inertia properties, state-estimation errors, communication and computation delays, thruster response delay, thrust-magnitude uncertainty, actuator timing errors, unmodeled translational and rotational dynamics, and residual friction in the testbed.
Such validation would also enable the combined influence of model mismatch, estimation uncertainty, and actuator nonidealities to be assessed under physically realized conditions.

In particular, verifying the autonomous switching mechanism under these nonideal hardware conditions would provide important insight into the practical applicability of the proposed method.
Such experiments would also allow direct assessment of whether the offline reference trajectory can be followed as intended and whether online replanning can effectively recover terminal performance when the target motion deviates from the nominal prediction.

Thus, as the next step toward practical implementation, experimental evaluation in a two-dimensional air-floating environment should be pursued.
Such experiments would strengthen the validation of the proposed hybrid guidance framework and provide a foundation for future extension to more general three-dimensional and hardware-oriented scenarios.

\section{CONCLUSION}
\label{sec:conclusion}
This paper presented a hybrid offline--online guidance method for the chaser spacecraft's final approach to spinning space debris.
The proposed method uses an offline-optimized trajectory as the nominal tracking reference, while the online NMPC framework generates candidate trajectories at replanning instants within a computationally feasible replanning schedule based on the updated chaser and target states.
An autonomous trajectory switching logic was introduced to determine the optimal trajectory among newly generated candidates. This logic suppresses unnecessary trajectory replacement while enabling corrective trajectory updates under target-motion uncertainty.

The simulation results demonstrated that the proposed framework improves terminal approach performance even when the initial prediction of the target motion contains significant errors.
In such a case, offline-only guidance resulted in degraded terminal alignment and physical contact with the target, whereas the proposed hybrid guidance recovered terminal docking-port proximity and docking-face alignment while avoiding collision.
These results indicate that the proposed framework can use the offline-optimized trajectory as a preplanned nominal approach while exploiting online NMPC-based candidate trajectories for corrective replanning when needed.

Furthermore, to evaluate the proposed method under more practical conditions, a MuJoCo-based dynamic simulation with discrete on/off thruster actuation was conducted.
The results confirmed that the hybrid guidance behavior can be reproduced in a physics-based simulation environment and that the selected reference or replanned trajectory can be followed with sufficient accuracy using binary thruster commands.
This result supports the implementation feasibility of the proposed framework as a guidance architecture for close-proximity operations with spinning non-cooperative targets.

Overall, the proposed framework provides a practical basis for adaptive and safety-constrained final-approach guidance.
Our future work will address extension to more general three-dimensional tumbling scenarios, systematic parameter selection, and experimental validation using a hardware-oriented testbed.


\bibliographystyle{elsarticle-num}
\bibliography{bibliography}

\end{document}